\documentclass[10pt,twocolumn,letterpaper]{article}

\usepackage[pagenumbers]{cvpr} %
\def\maketitlesupplementary{\newpage\twocolumn[\centering\Large\textbf{\thetitle}\\\vspace{0.5em}Appendix\\\vspace{1.0em}]}

\usepackage{cuted} %

\usepackage{currfile} %

\usepackage{caption} %

\newcommand{\bench}{AgentReconArena}

\usepackage{nicefrac}  %
\usepackage{pifont}   %
\usepackage{enumitem}  %
\usepackage{tikz}
\usepackage{colortbl}
\usepackage{multirow}  %
\usetikzlibrary{positioning,arrows.meta,calc}
\newcommand{\para}[1]{\noindent\textbf{#1}}

\newcommand{\comp}[1]{{\fontfamily{lmvtt}\selectfont #1}}

\usepackage{etoolbox}
\makeatletter
\newcommand{\dc@check}[1]{\ifcsundef{r@#1}{\def\dc@missing{1}}{}}
\newcommand{\dcref}[2]{%
  \def\dc@missing{0}%
  \forcsvlist{\dc@check}{#1}%
  \ifnum\dc@missing=1
    #2%
  \else
    \cref{#1}%
  \fi
}
\makeatother

\definecolor{cvprblue}{rgb}{0.21,0.49,0.74}
\usepackage[pagebackref,breaklinks,colorlinks,allcolors=cvprblue]{hyperref}

\def\confName{CVPR}
\def\confYear{2027}

\title{\bench{}: Benchmarking VLM Agents on 3D  Reconstruction}

\author{%
  Haoxuan Li\textsuperscript{1} \quad
  Ziya Erko{\c{c}}\textsuperscript{1} \quad
  Sebastian Schwarz\textsuperscript{2} \quad
  Lei Li\textsuperscript{3} \quad
  Angela Dai\textsuperscript{1} \quad
  Matthias Nie{\ss}ner\textsuperscript{1} \\[0.6em]
  \normalsize
  \textsuperscript{1}Technical University of Munich, Germany \quad
  \textsuperscript{2}AUDI AG, Germany \quad
  \textsuperscript{3}University of Virginia, USA
}

\begin{document}
\maketitle
\begin{strip}
\centering
\vspace{-3em}
  \captionsetup{hypcap=false}
  \includegraphics[width=\linewidth]{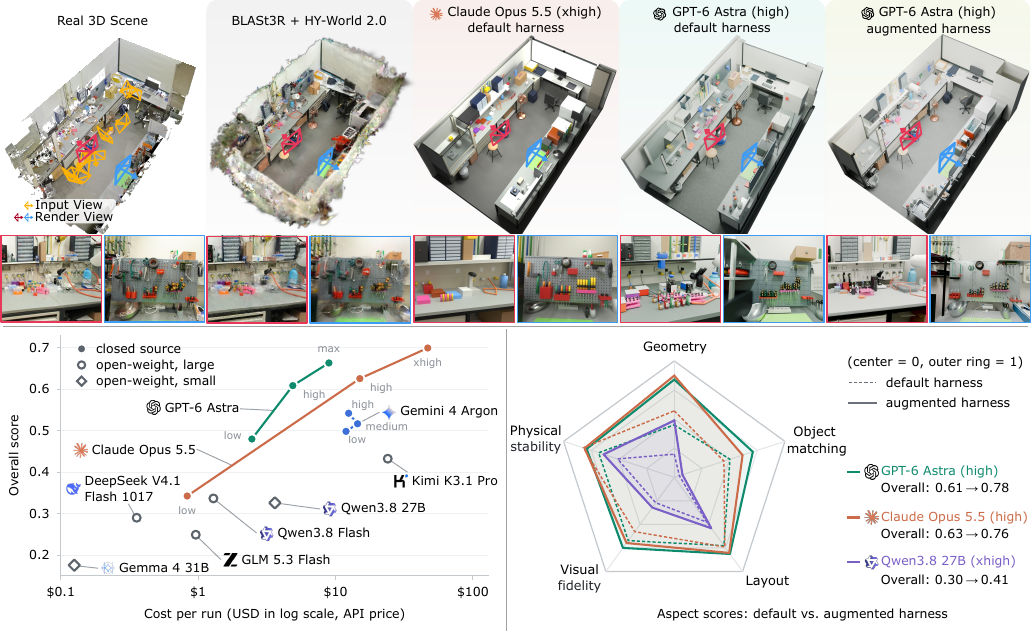}
  \vspace{-.7cm}
  \captionof{figure}{\bench{} is a systematic benchmark for agentic 3D reconstruction. \textbf{Top:} reconstructions of a scene by non-agentic and agentic reconstruction methods. \textbf{Bottom left:} a single overall score ranks base models; read together with the cost per run, it shows which model gives the best reconstruction for a given budget. \textbf{Bottom right:} we define five aspect scores
  that cover a reconstruction from geometry to physical stability. They also guide harness design: combining the components that our study found helpful yields an augmented harness that lifts all three base models.}
  \captionsetup{hypcap=true}
  \label{fig:teaser}
\vspace{0.5em}
\end{strip}

\begin{abstract}
Vision-language model (VLM) agents have recently been applied to 3D reconstruction. Instead of a point cloud or a radiance field, they produce structured scenes of separate, editable objects, enabling applications in content creation, digital twins, simulation, and robotics.
Existing evaluations use synthetic environments or isolated objects and assess only one or two aspects, typically the rendered appearance or the geometry error, whereas a usable reconstruction must also be correct in other aspects, such as objects and their arrangement.
We introduce \bench{}, a comprehensive benchmark for agentic structured 3D reconstruction on real ScanNet++ 
captures. It scores five complementary aspects, covering geometry, object matching, layout, visual fidelity and physical stability, and complements the perceptual aspects with human and VLM studies.
Using \bench{}, we study the two factors that shape reconstruction quality: the base VLM and the harness. We compare base models within the same default harness and decompose existing agentic 3D systems into reusable harness components that we evaluate individually and in combination. \bench{} clearly separates the base models and shows the strengths and weaknesses of each one across the five aspects. It also attributes harness gains to individual components, identifies the components that effectively improve the aspects they target, and finds that their combination improves every aspect over the default harness.
By making five complementary aspects of structured reconstruction measurable and attributing progress to the base model or to individual harness components, \bench{} provides a foundation for understanding and advancing agentic 3D reconstruction.
\end{abstract}

\section{Introduction}
\label{sec:intro}

Real-world 3D scenes are difficult to reconstruct faithfully from photos, because objects often crowd together and occlude one another. Established 3D reconstruction methods~\cite{mildenhall2021nerf,schoenberger2016sfm,kerbl20233dgs,wang2025vggt,wang2024dust3r,leroy2026blast3r} rely on multi-view geometry or feed-forward prediction. Frontier vision-language models (VLMs) offer a different approach~\cite{hu2024scenecraft,yang2024holodeck,sun20253d,lu2025ll3m,yin2026vision,xia2026sage,pfaff2026scenesmith,yang2026sceneweaver}.
Agents use modeling tools to construct separate objects with parts, materials, and physical properties, arrange them into a scene, and refine the reconstruction through visual feedback. The resulting structured scenes readily support editing and simulation, with broad applications in robotics and digital content creation. This raises a basic question: \textit{how faithfully can agents recover the structure and appearance of real scenes, compared with established non-agentic methods?}

Existing agentic generation benchmarks have limitations in scene coverage, reconstruction metrics, and disentanglement of models and harnesses. Evaluations on synthetic scenes or isolated objects~\cite{zhao2026sceneactbench,shen20264dcodebench,liu20263dharnessbench,li2026legoanything} do not establish performance in cluttered environments. Benchmarks based on real scene imagery~\cite{fang2026blenderworld,tang2026bvb}, however, lack 3D ground truth for evaluating geometry, individual objects, and layout. Evaluating these properties alongside appearance requires reference scans paired with accurate object annotations. Agentic systems also differ in both base models and their harnesses, i.e., the instructions, tools, and agent organization around each model. A harness combines multiple components, but existing benchmarks either fix the harness or compare complete variants, leaving each component's contribution unclear.

We introduce \bench{}, a comprehensive benchmark for agentic reconstruction of real indoor scenes. Agents are tasked with reconstructing complete, editable Blender scenes from sparse, posed photos of single- and multi-room ScanNet++~\cite{yeshwanth2023scannet++} environments with varying clutter. To evaluate individual objects and their physical stability, we annotate ground-truth object masks in evaluation views, distinguish scene structure from objects, and label each object's physical role. These annotations and reference scans support metrics on five aspects: \emph{geometry}, \emph{object matching}, \emph{layout}, \emph{visual fidelity}, and \emph{physical stability}.

Using \bench{}, we first compare base models ranging from closed-source frontier VLMs to small open-weight models under a shared default harness. Their per-aspect scores clearly separate the models and expose distinct strengths. For example, a model that excels at object appearance may lag in geometry, layout, or physical stability. With the base model fixed, we then analyze existing agentic 3D systems~\cite{hu2024scenecraft,yang2024holodeck,pfaff2026scenesmith,li2026legoanything}, decompose their recurring designs into reusable harness components, and evaluate each component alone and in combination. Because every reconstruction is scored on all five aspects, the gain of each component can be traced to the improved aspects. Scene measurement tools improve geometry and layout, per-object builders improve object matching and visual fidelity, and geometry checks improve physical stability. Combining components with these complementary effects improves all five aspects over the default harness.

In summary, our contributions are:
\begin{itemize}
    \item \bench{}, a comprehensive benchmark for agentic 3D reconstruction on real captures. We provide annotated real data and evaluation metrics on five aspects to score agentic reconstruction.
    \item Composable harness components derived from an extensive analysis of existing agentic 3D systems, and a systematic study of harnesses by augmenting components and evaluating on the five aspects.
\end{itemize}
We will release the code and data of \bench{}, along with an arena on private scenes that accepts competition submissions and will be kept up to date with the latest models and agentic methods.

\section{Related Work}
\label{sec:relatedwork}

\para{3D benchmarks for VLMs and agents.}
Early benchmarks probe the 3D understanding of VLMs through spatial question answering, such as counting objects or estimating their sizes in VSI-Bench~\cite{yang2025thinking}, without asking the model to produce 3D content. As agents began to build scenes, benchmarks turned to evaluating the built scenes~\cite{tam2026sceneeval,gu2025blendergym}: BVB~\cite{tang2026bvb} scores renders of animated scene reconstructions and BlenderWorld~\cite{fang2026blenderworld} checks renders and Blender files, both without 3D ground truth; 3DHarnessBench~\cite{liu20263dharnessbench} targets single objects, and LEGO-Bench~\cite{li2026legoanything} and SceneActBench~\cite{zhao2026sceneactbench} compare scenes against 3D, but on synthetic data. Real captures with 3D ground truth are the basis of reconstruction benchmarks~\cite{yeshwanth2023scannet++,dai2017scannet,schops2017multi}, which, however, evaluate non-agentic methods. \bench{} brings the two together: it evaluates agentic reconstruction on real captures against 3D ground truth and treats the harness as a variable alongside the base model, as summarized in \cref{tab:benchmarks}.

\para{Classic and learned 3D reconstruction.}
Classic reconstruction recovers camera poses and dense geometry by SfM and MVS~\cite{schoenberger2016sfm,schoenberger2016mvs}, on which NeRF~\cite{mildenhall2021nerf} and 3D Gaussian Splatting (3DGS)~\cite{kerbl20233dgs} optimize photorealistic representations. Both need many well-posed views, which has motivated two directions for sparse input. Feed-forward models predict poses and geometry from a few images in a single pass~\cite{wang2024dust3r,cabon2025must3r,keetha2026mapanything,jiang2025anysplat,lin2025depth,wang2025vggt,wang2026vggtomega,liu2025worldmirror,wang2026pi3} or combine learned matching with bundle adjustment~\cite{leroy2026blast3r}, and generative priors fill in what the photos do not show, by refining renders with diffusion (Difix3D+~\cite{wu2025difix3d+}), predicting Gaussians from a single image (FlashWorld~\cite{li2025flashworld}) or generating videos along new camera paths (HY-World 2.0~\cite{hy2026hyworld20}). \bench{} studies the agent's capability by comparing agent-produced reconstructions with non-agentic methods.

\para{Agentic 3D scene modeling and reconstruction.}
Instead of a single representation, LLM and VLM agents deliver structured scenes~\cite{sun20253d,pfaff2026scenesmith,xia2026sage}. Early systems write the code of a scene~\cite{sun20253d,hu2024scenecraft} or predict its layout~\cite{feng2023layoutgpt,sun2025layoutvlm}. Later systems surround the model with a richer harness: VIGA~\cite{yin2026vision} verifies its Blender code on renders, SceneSmith~\cite{pfaff2026scenesmith} and SAGE~\cite{xia2026sage} add physical and geometric checks, I-Design~\cite{ccelen2024design} and WorldCraft~\cite{liu2025worldcraft} split layout and object design among specialized agents, and WorldClaw~\cite{guo2026worldclaw} combines planning, asset generation and refinement for outdoor worlds. Since each system is evaluated as a whole on its own tasks, often alongside earlier models, it remains unclear what each design contributes. We decompose them into harness components and evaluate each component alone and in combination under a single protocol.

\begin{table}[t]
  \providecommand{\yes}{\textcolor{ForestGreen}{\ding{51}}}
  \providecommand{\no}{\textcolor{BrickRed}{\ding{55}}}
  \providecommand{\half}{\textcolor{Orange}{$\sim$}}
  \caption{3D agentic benchmarks. \bench{} is the only benchmark that scores reconstructions against 3D ground truth, measures the most aspects of reconstruction quality, and studies the harness component by component. \emph{Eval aspects}: the number of reconstruction quality aspects that a benchmark scores directly with a numerical metric / indirectly with a VLM or human judge.}
  \vspace{-.3cm}
  \label{tab:benchmarks}
  \centering\footnotesize
  \setlength{\tabcolsep}{3pt}
  \resizebox{\linewidth}{!}{\begin{tabular}{@{}l ccccc@{}}
    \toprule
    \textbf{Evaluation} & \textbf{Scene} & \textbf{Real 3D} & \textbf{Eval aspects} & \textbf{Human} & \textbf{Harness} \\
     & \textbf{level} & \textbf{scene} & \textbf{direct\,/\,indirect} & \textbf{study} & \textbf{study} \\
    \midrule
    BVB~\cite{tang2026bvb}                      & \yes  & \no   & 1\,/\,3 & \yes & \no   \\
    SceneActBench~\cite{zhao2026sceneactbench}  & \yes  & \no   & 3\,/\,1 & \no  & \no   \\
    3DHarnessBench~\cite{liu20263dharnessbench} & \no   & \no   & 3\,/\,2 & \no  & per harness \\
    LEGO-Bench~\cite{li2026legoanything}        & \yes  & \no   & 3\,/\,1 & \yes & per harness \\
    BlenderWorld~\cite{fang2026blenderworld}    & partial & \no   & 0\,/\,5 & \yes & \no   \\
    \midrule
    \bench{} (ours)                             & \yes  & \yes  & \textbf{5\,/\,3} & \yes & \textbf{per component} \\
    \bottomrule
  \end{tabular}}
  \vspace{-0.5cm}
\end{table}

\section{The \bench{} Benchmark}
\label{sec:method}

\begin{figure*}[t]
  \centering
  \includegraphics[width=\textwidth]{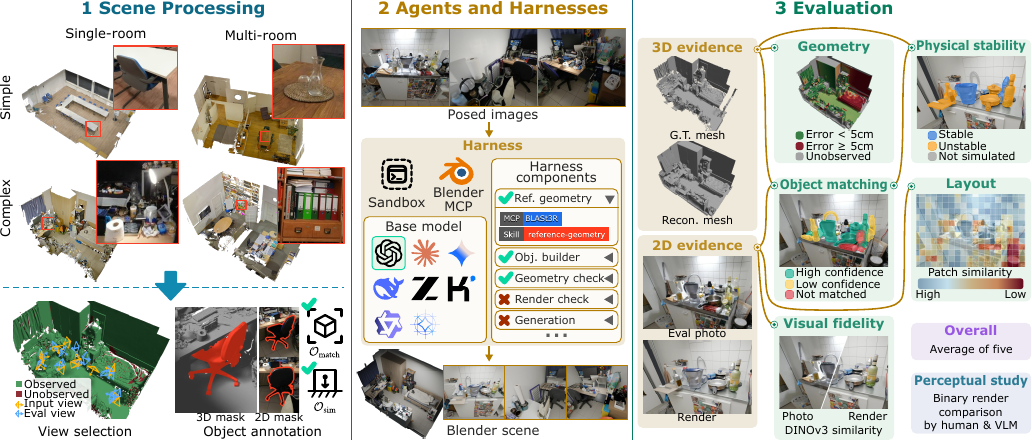}
  \vspace{-.7cm}
  \caption{Overview of \bench{}. \textbf{(1) Scene processing}: we group real scenes by the number of rooms and their complexity, select sparse input photos and held-out evaluation photos by maximizing the observed region, and annotate object masks and the subsets of objects for object matching ($\mathcal{O}_\text{match}$) and for the physics simulation ($\mathcal{O}_\text{sim}$). \textbf{(2) Agents and harnesses}: from the posed input photos, an agent builds a Blender scene in a sandbox through the Blender MCP server; we change the base model and the activated harness components to study their effects. \textbf{(3) Evaluation}: geometry is compared with the laser scan in the observed region, objects are matched to the annotated masks, physical stability is tested in simulation, and layout and visual fidelity compare renders with the evaluation photos by DINOv3 patch and image similarity; the overall score is the mean of the five, complemented by pairwise render comparisons by humans and VLMs.}
  \label{fig:overview}
  \vspace{-0.5cm}
\end{figure*}

We present \bench{}, a benchmark for agentic 3D scene reconstruction. We take real scans from ScanNet++~\cite{yeshwanth2023scannet++}, annotate the objects and select views for task input and evaluation. The agents are given input views with their ground-truth poses and are asked to deliver a reconstruction of the scene in Blender. The Blender scene is scored with metrics built on the annotations and checked against human and VLM judgments. An overview of the benchmark is shown in \cref{fig:overview}.

\subsection{Task}
\label{sec:task}
Given posed photos of a real indoor scene, an agent reconstructs the scene in Blender~\cite{BlenderDevelopmentTeam}. The input consists of photos from the views $\mathcal{V}_\text{in}$ with their camera intrinsics and ground-truth poses. The deliverable is a Blender file that models the 3D scene and every visible object at real scale: the room structure, each object as a separate, named object with its parts grouped, and materials and lights so that the scene can be rendered. The agent decides by itself when the scene is done; there is no time or token limit.

\subsection{Data and Annotations}
\label{sec:data}
We build the benchmark on real captures from ScanNet++~\cite{yeshwanth2023scannet++}. We select the scenes along two axes that challenge an agent's reconstruction capability. The first is the extent of the scene: a single room, or several connected rooms whose layout the agent must infer. The second is the complexity of the objects: a few large pieces of furniture in a regular arrangement (simple), or many objects of different sizes, including small and cluttered ones (complex). Crossing the two axes gives four categories: \emph{single-room simple}, \emph{single-room complex}, \emph{multi-room simple}, and \emph{multi-room complex}, as visualized in \cref{fig:overview}. The cluttered objects in the complex scenes set our scenes apart from the synthetic scenes and objects used by existing evaluations~\cite{zhao2026sceneactbench,liu20263dharnessbench,li2026legoanything} and make them considerably more challenging.\looseness=-1

\para{Views and annotations.} From the DSLR photos of each scene, we greedily select the input views $\mathcal{V}_\text{in}$ until they see on average 90\% of the surface of each object, and the evaluation views $\mathcal{V}_\text{eval}$ by the same coverage from the views that are far from the input views. On every evaluation photo $I_j$ we annotate the mask $M_{ij}$ of each object $o_i$. We further annotate two subsets of the objects $\mathcal{O}$: $\mathcal{O}_\text{match}$, the objects scored in object matching, which excludes the building structure such as walls and floor, and $\mathcal{O}_\text{sim}$, the free-standing objects that are not fixed to the building and are simulated for physical stability. The supplemental material details the view selection and the annotation procedure.

\begin{table}[t]
  \providecommand{\yes}{\textcolor{ForestGreen}{\ding{51}}}
  \providecommand{\no}{\textcolor{BrickRed}{\ding{55}}}
  \caption{Evaluation aspects and metrics. The perceptual aspects are also evaluated by humans and VLMs.}
  \vspace{-.3cm}
  \label{tab:metrics}
  \centering\footnotesize
  \setlength{\tabcolsep}{3pt}
  \resizebox{\linewidth}{!}{\begin{tabular}{@{}llc@{}}
    \toprule
    \textbf{Aspect} & \textbf{Metric} & \textbf{Perceptual study} \\
    \midrule
    Geometry           & F-score at 5\,cm of the input visible region & \no \\
    Object matching    & ratio of matched objects, weighted by SAM~3 confidence & \yes \\
    Layout             & DINOv3 patch-wise similarity & \yes \\
    Visual fidelity    & DINOv3 global similarity & \yes \\
    Physical stability & ratio of objects stable in simulation & \no \\
    \midrule
    Overall            & mean of the five aspect scores & \yes \\
    Cost               & API price; tokens; wall-clock time & -- \\
    \bottomrule
  \end{tabular}}
  \vspace{-0.5cm}
\end{table}

\subsection{Metrics}
\label{sec:metrics}
To faithfully evaluate the quality of the reconstruction, we assess five important aspects relevant to applications such as simulation or robotics: the \emph{geometry}, \emph{object matching}, \emph{layout} (i.e., object arrangement), \emph{visual fidelity}, and \emph{physical stability}. Each aspect is evaluated with a metric with values in $[0,1]$, and the overall score is defined as the average of the metrics: $S=\nicefrac{1}{5}\,(S_\text{geo}+S_\text{obj}+S_\text{lay}+S_\text{vis}+S_\text{phys})$, so that every aspect contributes evenly to the score. We further conduct a perceptual study on object matching, visual fidelity, and layout to validate that these metrics agree with human perception. We also report the cost of each run at the provider's API prices, with its tokens and wall-clock time. A summary of the metrics is shown in \cref{tab:metrics}.

\begin{figure*}[t]
  \centering
  \includegraphics[width=\linewidth]{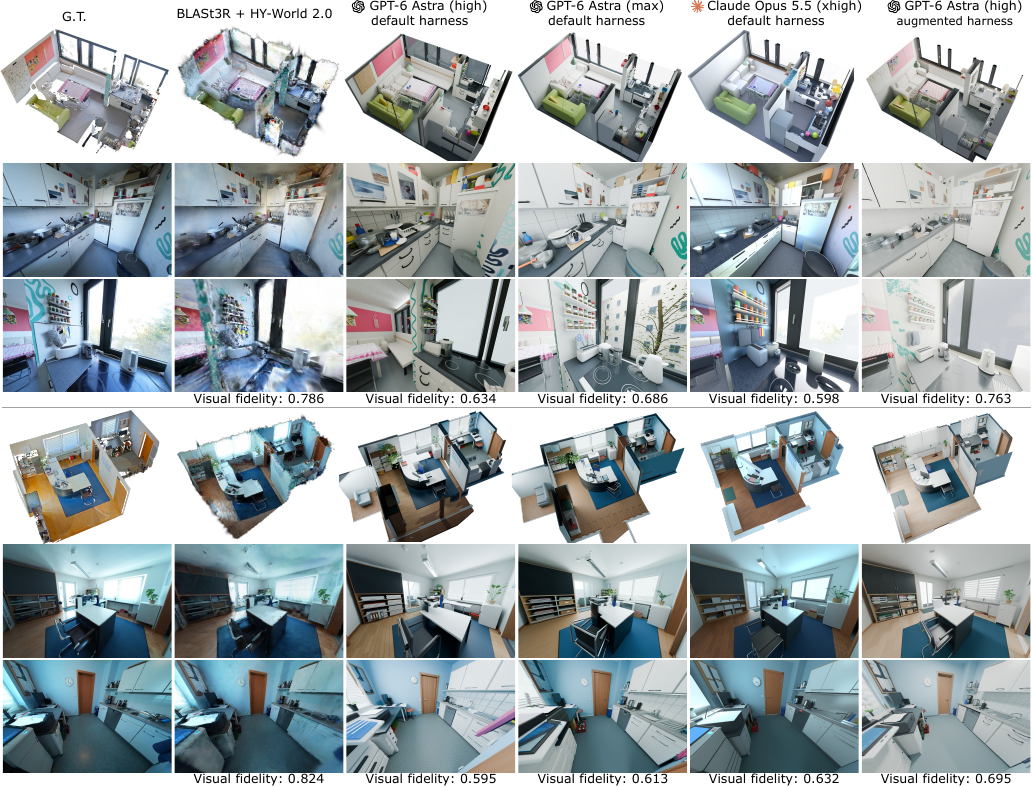}
  \vspace{-.7cm}
  \caption{Reconstructions of two real scenes by a non-agentic pipeline (BLASt3R~\cite{leroy2026blast3r} + HY-World 2.0~\cite{hy2026hyworld20}) and by agentic methods. Our visual fidelity score aligns with the visual similarity of the renderings.}
  \label{fig:main_visual}
  \vspace{-0.5cm}
\end{figure*}

\para{Geometry.} Geometry measures whether the reconstructed surfaces lie where the real surfaces are. Navigation, manipulation, and measuring a room rely on geometry, which is also the aspect on which classic reconstruction is evaluated. We compare the surfaces of the delivered scene with the laser scan. Geometry can only be judged where the capture tells what is there, so we restrict it to the observable range $\Omega$, the part of the volume observed by the laser scanner that at least one input photo sees. This way neither the reconstruction nor the ground truth is penalized for regions nobody observed. We sample the ground-truth mesh and the reconstruction uniformly with $10^4$ points per m$^2$. Both point sets are cropped to $\Omega$, denoting $\mathcal{X}$ for the ground truth and $\hat{\mathcal{X}}$ for the reconstruction. With $d(\cdot,\cdot)$ the point-to-set distance and $\tau=5$\,cm, the geometry score is the F-score $S_\text{geo}=2PR/(P+R)$ of
\vspace{-0.2cm}
\begin{equation}
  \resizebox{0.9\linewidth}{!}{$\displaystyle
  P=\frac{1}{|\hat{\mathcal{X}}|}\sum_{\hat x\in\hat{\mathcal{X}}}\big[d(\hat x,\mathcal{X})<\tau\big],\qquad
  R=\frac{1}{|\mathcal{X}|}\sum_{x\in\mathcal{X}}\big[d(x,\hat{\mathcal{X}})<\tau\big].$}
  \label{eq:geometry}
  \vspace{-0.2cm}
\end{equation}
where $[\cdot]$ is 1 if the condition holds and 0 otherwise, and $P$ and $R$ are the precision and recall.

\para{Object matching.} The object matching score measures whether the scene's objects are reconstructed and resemble the real ones. Agents typically fail at the object level, leaving objects out, especially small ones, or building them unlike the real ones, however, scene-level metrics hide such failures, so we score the objects against the object annotations.
To find which object of the delivered scene reconstructs which annotated object, we use SAM~3~\cite{carion2026sam3} to track object masks $M_{ij}$ from the photo $I_j$ to the rendering $\hat I_j$ of the reconstruction at the same view. This gives a tracked mask $\tilde M_{ij}$ and a confidence logit $\ell_{ij}$. We then compute the intersection of the tracked mask with the projected mask $\hat M_{cj}$ of any reconstructed part $\hat{g}_c$ in the view and score the matching of $o_i$ and $\hat{g}_c$ as
\vspace{-0.2cm}
\begin{equation}
  \rho_{ic}=\frac{\sum_{v_j\in\mathcal{V}_\text{eval}} \sigma(\ell_{ij})\,|\tilde M_{ij}\cap \hat M_{cj}|}{\sum_{v_j\in\mathcal{V}_\text{eval}} |\hat M_{cj}|}.
  \label{eq:matching}
  \vspace{-0.2cm}
\end{equation}
where $\sigma$ is the sigmoid function and $|\cdot|$ the pixel area of a mask.
Parts, i.e., the building blocks of objects in the delivered scene, are assigned greedily in descending order of $\rho_{ic}$ (if $\rho_{ic}\ge0.4$), each to at most one object. 
The parts assigned to $o_i$ form its reconstruction, regardless of how the agent names them or where it places them; the assignment also follows the hierarchy of the delivered scene, so that unseen parts grouped with an object's parts are assigned to that object.
The score reflects both the presence of the objects and their similarity to the real ones: an object counts only if it is matched and is weighted by the confidence of the tracking, which is related to the similarity to the real object. We therefore define it as the ratio of matched objects weighted by the normalized confidence:
\vspace{-0.2cm}
\begin{equation}
  \resizebox{0.9\linewidth}{!}{$\displaystyle S_\text{obj}=\frac{1}{|\mathcal{O}_\text{match}|}\sum_{o_i\in\mathcal{O}_\text{match}} \delta_i\cdot\underbrace{\min\!\Big(\max\!\Big(\frac{\max_{v_j\in\mathcal{V}_\text{eval}}\ell_{ij}}{\kappa},\,0\Big),\,1\Big)}_{\text{normalized confidence}},$}
  \label{eq:objects}
  \vspace{-0.2cm}
\end{equation}
where $\mathcal{O}_\text{match}$ is the set of objects included in object matching, $\delta_i=1$ if a reconstructed object is matched to $o_i$ and $0$ otherwise, and $\kappa=7$ normalizes the logit to $[0,1]$, as a measure of similarity to the ground truth.

\providecommand{\mlogo}[1]{\raisebox{-0.18em}{\includegraphics[height=0.95em]{fig/logos/#1}}\hspace{0.3em}}
\begin{table*}[t]
  \caption{Evaluation of base models. \bench{} clearly separates the base models and shows the strengths and weaknesses of each model across geometry (Geo.), object matching (Obj.), layout (Lay.), visual fidelity (Vis.) and physical stability (Phys.). Both human and VLM judgments agree closely with our metrics. The non-agentic references (bottom) score higher on geometry, layout, and visual fidelity but produce no structured scene with separate objects.
  All runs in the default harness on 20 real scenes. Cells are shaded from {\setlength{\fboxsep}{1pt}\colorbox{BrickRed!31}{worst}} to {\setlength{\fboxsep}{1pt}\colorbox{ForestGreen!31}{best}} within each column. }
  \vspace{-.3cm}
  \label{tab:base_models}
  \centering\footnotesize
  \setlength{\tabcolsep}{3pt}
  \renewcommand{\arraystretch}{0.95}
  \resizebox{\linewidth}{!}{\begin{tabular}{@{}ll cccccc cccc cccc rrr@{}}
    \toprule
    & & \multicolumn{6}{c}{\textbf{Metrics}} & \multicolumn{4}{c}{\textbf{VLM judge}} & \multicolumn{4}{c}{\textbf{Human}} & \multicolumn{3}{c}{\textbf{Cost}} \\
    \cmidrule(lr){3-8} \cmidrule(lr){9-12} \cmidrule(lr){13-16} \cmidrule(l){17-19}
    \textbf{Model} & \textbf{Thinking} & \textbf{Geo.}$\uparrow$ & \textbf{Obj.}$\uparrow$ & \textbf{Lay.}$\uparrow$ & \textbf{Vis.}$\uparrow$ & \textbf{Phys.}$\uparrow$ & \textbf{Overall}$\uparrow$ & \textbf{Obj.}$\uparrow$ & \textbf{Lay.}$\uparrow$ & \textbf{Vis.}$\uparrow$ & \textbf{Overall}$\uparrow$ & \textbf{Obj.}$\uparrow$ & \textbf{Lay.}$\uparrow$ & \textbf{Vis.}$\uparrow$ & \textbf{Overall}$\uparrow$ & \textbf{\$}$\downarrow$ & \textbf{Tok.\,(M)}$\downarrow$ & \textbf{Min.}$\downarrow$\\
    \midrule
    \mlogo{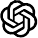}GPT-6 Astra & low & \cellcolor{BrickRed!15}0.231 & 0.315 & \cellcolor{ForestGreen!5}0.616 & \cellcolor{ForestGreen!16}0.577 & \cellcolor{ForestGreen!12}0.661 & \cellcolor{ForestGreen!5}0.480 & 1067 & 1008 & 1044 & 1031 & 1000 & \cellcolor{ForestGreen!6}1085 & 1029 & 1028 & 2.46 & 1.2 & 9 \\
    \mlogo{openai}GPT-6 Astra & high & \cellcolor{ForestGreen!10}0.455 & \cellcolor{ForestGreen!22}0.488 & \cellcolor{ForestGreen!21}0.726 & \cellcolor{ForestGreen!27}0.692 & \cellcolor{ForestGreen!14}0.681 & \cellcolor{ForestGreen!20}0.608 & \cellcolor{ForestGreen!19}1612 & \cellcolor{ForestGreen!18}1479 & \cellcolor{ForestGreen!18}1588 & \cellcolor{ForestGreen!18}1583 & \cellcolor{ForestGreen!22}1331 & \cellcolor{ForestGreen!20}1288 & \cellcolor{ForestGreen!24}1327 & \cellcolor{ForestGreen!24}1341 & 4.89 & 2.5 & 23 \\
    \mlogo{openai}GPT-6 Astra & max & \cellcolor{ForestGreen!18}0.532 & \cellcolor{ForestGreen!31}\textbf{0.572} & \cellcolor{ForestGreen!28}0.770 & \cellcolor{ForestGreen!31}\textbf{0.733} & \cellcolor{ForestGreen!18}0.708 & \cellcolor{ForestGreen!27}0.663 & \cellcolor{ForestGreen!31}\textbf{1937} & \cellcolor{ForestGreen!31}\textbf{1811} & \cellcolor{ForestGreen!31}\textbf{1943} & \cellcolor{ForestGreen!31}\textbf{1939} & \cellcolor{ForestGreen!31}\textbf{1464} & \cellcolor{ForestGreen!27}1391 & \cellcolor{ForestGreen!31}\textbf{1424} & \cellcolor{ForestGreen!31}\textbf{1439} & 8.94 & 4.9 & 35 \\
    \mlogo{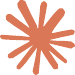}Claude Opus 5.5 & low & \cellcolor{BrickRed!25}0.138 & \cellcolor{BrickRed!28}0.044 & \cellcolor{BrickRed!13}0.489 & \cellcolor{BrickRed!15}0.261 & \cellcolor{ForestGreen!27}0.782 & \cellcolor{BrickRed!11}0.343 & \cellcolor{BrickRed!22}489 & \cellcolor{BrickRed!19}549 & \cellcolor{BrickRed!22}489 & \cellcolor{BrickRed!22}487 & \cellcolor{BrickRed!19}730 & \cellcolor{BrickRed!14}794 & \cellcolor{BrickRed!19}737 & \cellcolor{BrickRed!20}725 & 0.83 & 0.4 & 1 \\
    \mlogo{claude}Claude Opus 5.5 & high & \cellcolor{ForestGreen!19}0.535 & \cellcolor{ForestGreen!17}0.451 & \cellcolor{ForestGreen!24}0.743 & \cellcolor{ForestGreen!20}0.617 & \cellcolor{ForestGreen!27}0.781 & \cellcolor{ForestGreen!22}0.625 & \cellcolor{ForestGreen!9}1343 & \cellcolor{ForestGreen!16}1441 & \cellcolor{ForestGreen!11}1398 & \cellcolor{ForestGreen!12}1403 & \cellcolor{ForestGreen!13}1194 & \cellcolor{ForestGreen!16}1236 & \cellcolor{ForestGreen!13}1177 & \cellcolor{ForestGreen!15}1209 & 15.02 & 23.5 & 64 \\
    \mlogo{claude}Claude Opus 5.5 & xhigh & \cellcolor{ForestGreen!31}\textbf{0.646} & \cellcolor{ForestGreen!29}0.556 & \cellcolor{ForestGreen!31}\textbf{0.792} & \cellcolor{ForestGreen!27}0.689 & \cellcolor{ForestGreen!31}\textbf{0.812} & \cellcolor{ForestGreen!31}\textbf{0.699} & \cellcolor{ForestGreen!24}1731 & \cellcolor{ForestGreen!31}\textbf{1811} & \cellcolor{ForestGreen!26}1803 & \cellcolor{ForestGreen!27}1817 & \cellcolor{ForestGreen!27}1409 & \cellcolor{ForestGreen!31}\textbf{1455} & \cellcolor{ForestGreen!27}1374 & \cellcolor{ForestGreen!30}1422 & 46.88 & 73.0 & 143 \\
    \mlogo{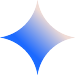}Gemini 4 Argon & low & \cellcolor{BrickRed!12}0.259 & \cellcolor{ForestGreen!3}0.321 & \cellcolor{ForestGreen!6}0.621 & \cellcolor{ForestGreen!13}0.544 & \cellcolor{ForestGreen!23}0.746 & \cellcolor{ForestGreen!7}0.498 & 1087 & \cellcolor{ForestGreen!3}1116 & 1064 & 1070 & \cellcolor{ForestGreen!4}1067 & \cellcolor{ForestGreen!8}1114 & \cellcolor{ForestGreen!5}1061 & \cellcolor{ForestGreen!4}1059 & 11.92 & 9.4 & 72 \\
    \mlogo{gemini}Gemini 4 Argon & medium & \cellcolor{BrickRed!10}0.277 & \cellcolor{ForestGreen!7}0.361 & \cellcolor{ForestGreen!10}0.644 & \cellcolor{ForestGreen!14}0.556 & \cellcolor{ForestGreen!23}0.746 & \cellcolor{ForestGreen!9}0.517 & \cellcolor{ForestGreen!3}1156 & \cellcolor{ForestGreen!7}1198 & \cellcolor{ForestGreen!3}1167 & \cellcolor{ForestGreen!3}1163 & \cellcolor{ForestGreen!6}1095 & \cellcolor{ForestGreen!6}1095 & \cellcolor{ForestGreen!7}1089 & \cellcolor{ForestGreen!6}1080 & 14.46 & 11.4 & 89 \\
    \mlogo{gemini}Gemini 4 Argon & high & \cellcolor{BrickRed!6}0.313 & \cellcolor{ForestGreen!9}0.375 & \cellcolor{ForestGreen!11}0.656 & \cellcolor{ForestGreen!15}0.570 & \cellcolor{ForestGreen!29}0.795 & \cellcolor{ForestGreen!12}0.542 & \cellcolor{ForestGreen!5}1221 & \cellcolor{ForestGreen!9}1253 & \cellcolor{ForestGreen!4}1204 & \cellcolor{ForestGreen!5}1213 & \cellcolor{ForestGreen!3}1057 & \cellcolor{ForestGreen!6}1088 & \cellcolor{ForestGreen!6}1073 & \cellcolor{ForestGreen!3}1048 & 12.45 & 9.0 & 78 \\
    \midrule
    \mlogo{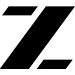}GLM 5.3 Flash & max & \cellcolor{BrickRed!26}0.130 & \cellcolor{BrickRed!29}0.033 & \cellcolor{BrickRed!19}0.446 & \cellcolor{BrickRed!19}0.212 & \cellcolor{BrickRed!18}0.426 & \cellcolor{BrickRed!22}0.249 & \cellcolor{BrickRed!25}389 & \cellcolor{BrickRed!24}418 & \cellcolor{BrickRed!26}390 & \cellcolor{BrickRed!25}392 & \cellcolor{BrickRed!21}691 & \cellcolor{BrickRed!23}660 & \cellcolor{BrickRed!21}711 & \cellcolor{BrickRed!22}692 & 0.96 & 17.5 & 80 \\
    \mlogo{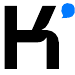}Kimi K3.1 Pro & max & \cellcolor{BrickRed!17}0.209 & \cellcolor{BrickRed!11}0.197 & 0.570 & \cellcolor{ForestGreen!10}0.517 & \cellcolor{ForestGreen!13}0.669 & 0.432 & \cellcolor{BrickRed!9}843 & \cellcolor{BrickRed!11}765 & \cellcolor{BrickRed!10}812 & \cellcolor{BrickRed!10}802 & \cellcolor{BrickRed!5}928 & \cellcolor{BrickRed!10}852 & \cellcolor{BrickRed!4}939 & \cellcolor{BrickRed!6}910 & 23.99 & 59.3 & 131 \\
    \mlogo{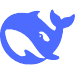}DeepSeek V4.1 Flash 1017 & max & \cellcolor{BrickRed!24}0.147 & \cellcolor{BrickRed!24}0.084 & \cellcolor{BrickRed!15}0.473 & \cellcolor{BrickRed!8}0.324 & \cellcolor{BrickRed!18}0.424 & \cellcolor{BrickRed!17}0.290 & \cellcolor{BrickRed!17}611 & \cellcolor{BrickRed!17}598 & \cellcolor{BrickRed!18}606 & \cellcolor{BrickRed!17}604 & \cellcolor{BrickRed!13}817 & \cellcolor{BrickRed!14}795 & \cellcolor{BrickRed!12}835 & \cellcolor{BrickRed!12}836 & 0.36 & 33.0 & 113 \\
    \mlogo{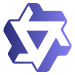}Qwen3.8 Flash & max & \cellcolor{BrickRed!24}0.146 & \cellcolor{BrickRed!21}0.111 & \cellcolor{BrickRed!10}0.506 & \cellcolor{BrickRed!4}0.368 & 0.552 & \cellcolor{BrickRed!12}0.337 & \cellcolor{BrickRed!14}713 & \cellcolor{BrickRed!13}712 & \cellcolor{BrickRed!15}680 & \cellcolor{BrickRed!14}692 & \cellcolor{BrickRed!7}902 & \cellcolor{BrickRed!11}847 & \cellcolor{BrickRed!7}894 & \cellcolor{BrickRed!8}891 & 1.29 & 45.3 & 303 \\
    \midrule
    \mlogo{qwen}Qwen3.8 27B & xhigh & \cellcolor{BrickRed!22}0.167 & \cellcolor{BrickRed!24}0.081 & \cellcolor{BrickRed!13}0.487 & \cellcolor{BrickRed!8}0.324 & 0.572 & \cellcolor{BrickRed!13}0.326 & \cellcolor{BrickRed!19}566 & \cellcolor{BrickRed!17}593 & \cellcolor{BrickRed!19}572 & \cellcolor{BrickRed!18}574 & \cellcolor{BrickRed!16}767 & \cellcolor{BrickRed!17}749 & \cellcolor{BrickRed!17}763 & \cellcolor{BrickRed!17}755 & 3.62 & 33.5 & 214 \\
    \mlogo{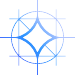}Gemma 4 31B & high & \cellcolor{BrickRed!31}0.083 & \cellcolor{BrickRed!31}0.018 & \cellcolor{BrickRed!31}0.363 & \cellcolor{BrickRed!31}0.090 & \cellcolor{BrickRed!31}0.324 & \cellcolor{BrickRed!31}0.176 & \cellcolor{BrickRed!31}234 & \cellcolor{BrickRed!31}249 & \cellcolor{BrickRed!31}241 & \cellcolor{BrickRed!31}229 & \cellcolor{BrickRed!31}549 & \cellcolor{BrickRed!31}550 & \cellcolor{BrickRed!31}567 & \cellcolor{BrickRed!31}563 & 0.13 & 0.6 & 21 \\
    \midrule
    BLASt3R + HY-World 2.0~\cite{hy2026hyworld20} & -- & 0.778 & -- & 0.867 & 0.866 & -- & -- & -- & -- & -- & -- & -- & -- & -- & -- & -- & -- & -- \\
    BLASt3R + 3DGS~\cite{kerbl20233dgs} & -- & 0.863 & -- & 0.794 & 0.794 & -- & -- & -- & -- & -- & -- & -- & -- & -- & -- & -- & -- & --  \\
    \cmidrule(l){1-19}
    BLASt3R~\cite{leroy2026blast3r} (point cloud) & -- & 0.879 & -- & -- & -- & -- & -- & -- & -- & -- & -- & -- & -- & -- & -- & -- & -- & --  \\
    $\pi^3$X~\cite{wang2026pi3} & -- & 0.819 & -- & -- & -- & -- & -- & -- & -- & -- & -- & -- & -- & -- & -- & -- & -- & --  \\
    \bottomrule
  \end{tabular}}
  \vspace{-0.5cm}
\end{table*}

\para{Layout.} Layout measures whether the objects are arranged as in the real scene, that is, in the right places, at the right sizes and next to the right neighbors. It matters for planning paths and grasps and is missed by the geometry score, which large surfaces dominate. We compare the rendering $\hat I_j$ with the held-out photo $I_j$ at every evaluation view $v_j\in\mathcal{V}_\text{eval}$ position by position in the feature space of DINOv3~\cite{simeoni2025dinov3},
\vspace{-0.2cm}
\begin{equation}
  \resizebox{0.9\linewidth}{!}{$\displaystyle S_\text{lay}=\frac{1}{|\mathcal{V}_\text{eval}|}\sum_{v_j\in\mathcal{V}_\text{eval}}\max\!\Big(0,\frac{1}{|\mathcal{Q}|}\sum_{q\in\mathcal{Q}}\cos\!\big(f_q(I_j),f_q(\hat I_j)\big)\Big),$}
  \label{eq:dino}
  \vspace{-0.2cm}
\end{equation}
where $\mathcal{Q}$ is the grid of DINOv3 patches and $f_q(\cdot)$ the patch token at position $q\in\mathcal{Q}$. A missing, misplaced or mis-sized object changes the features where it should be, while DINOv3 features are robust to the lighting and exposure differences that dominate pixel errors for hand-built scenes.

\para{Visual fidelity.} Visual fidelity measures whether the reconstruction gives the same overall visual impression as the real scene. It matters for content creation and for training vision-action models in simulation. We compare the global DINOv3 embeddings of the render and the held-out photo,
\vspace{-0.2cm}
\begin{equation}
  \resizebox{0.9\linewidth}{!}{$\displaystyle S_\text{vis}=\frac{1}{|\mathcal{V}_\text{eval}|}\sum_{v_j\in\mathcal{V}_\text{eval}}\max\!\big(0,\cos\!\big(f_\text{cls}(I_j),f_\text{cls}(\hat I_j)\big)\big),$}
  \label{eq:visual_fidelity}
  \vspace{-0.2cm}
\end{equation}
where $f_\text{cls}$ is the class token, which captures what the view looks like as a whole rather than where each part is.

\para{Physical stability.} Physical stability measures whether the reconstructed scene is stable for simulation, i.e., whether its objects matched to $\mathcal{O}_\text{sim}$ stay in place under gravity. A scene for simulation or robotics is useless if a chair floats above the floor or a cup sinks into the table, and such errors are invisible in the renders. Each object of the reconstruction that is matched to an object in $\mathcal{O}_\text{sim}$ is decomposed into convex pieces and simulated alone in MuJoCo~\cite{todorov2012mujoco} for 10\,s under gravity with the rest of the scene fixed; an object is stable if its centroid moves less than 5\,cm, and the stability score $S_\text{phys}$ is the ratio of stable objects among the simulated ones.

\para{Human and VLM judgments.} Humans and VLM judges choose the better of two reconstructions rendered from the camera of a held-out photo, and we aggregate the choices into Elo scores with the Bradley--Terry model~\cite{bradley1952rank}.

\subsection{Harnesses}
\label{sec:harnesses}
A harness determines how the agent is instructed, which tools it can call, and how the work is split among agents. Agentic 3D systems~\cite{hu2024scenecraft,yang2024holodeck,pfaff2026scenesmith,li2026legoanything} each propose a full harness and report its result as a whole, leaving the contribution of each design choice unmeasured. To measure these contributions separately, we take the design choices that several of the systems share and implement each as a self-contained \emph{harness component}. We add the components to a \emph{default harness}, a single agent in the Codex CLI with the CLI's own system prompt and built-in tools, plus the Blender MCP (Model Context Protocol) server and the task prompt. Each component is added to the default harness alone or together with others, so that the gain can be attributed to the added components.

\para{Components.} We analyze recent agentic 3D reconstruction and generation approaches and decompose their recurring design choices into 21 harness components (\cref{tab:components}). We group the components into four categories by how they change the way the agent works. \emph{Compute} components let the agent spend more compute on the same task. \emph{Organization} components divide the work among several agents. Components in \emph{Instructions} change how a single agent works through its prompt. Components in \emph{Tools} add new capabilities as tools that the agent calls on demand. The supplemental material details every component.

\para{Combinations.} A combination merges the instructions and tools of its components and adds instructions for using them together. We combine components that target the same reconstruction aspect, to test whether their gains add up, and components that target different aspects, to test whether one harness can improve every aspect.

\section{Experiments}
\label{sec:experiments}

\begin{table*}[t]
  \caption{Harness study with \bench{}. We decompose recurring harness designs into components and add each component alone to the default harness, which shows its effect on every aspect; combinations of components show whether their gains add up. All runs use GPT-6 Astra (high) on 8 real scenes. Cells are shaded by the change over the default harness, from {\setlength{\fboxsep}{1pt}\colorbox{BrickRed!45}{lower}} to {\setlength{\fboxsep}{1pt}\colorbox{ForestGreen!45}{higher}}.}
  \vspace{-.3cm}
  \label{tab:components}\label{tab:design_space}
  \centering\footnotesize
  \setlength{\tabcolsep}{3pt}
  \renewcommand{\arraystretch}{0.95}
  \resizebox{\linewidth}{!}{\begin{tabular}{@{}lll cccccc r@{}}
    \toprule
    \textbf{Category} & \textbf{Component} & \textbf{Description} & \textbf{Geo.}$\uparrow$ & \textbf{Obj.}$\uparrow$ & \textbf{Lay.}$\uparrow$ & \textbf{Vis.}$\uparrow$ & \textbf{Phys.}$\uparrow$ & \textbf{Overall}$\uparrow$ & \textbf{Cost (\$)}$\downarrow$ \\
    \midrule
    Default & Default harness & one agent with the task prompt, a shell and Blender & 0.451 & 0.503 & 0.726 & 0.673 & 0.683 & 0.607 & 5.2 \\
    \midrule
    Compute & Keep improving (10 rounds)~\cite{yin2026vision,hu2024scenecraft} & continues in its session for more rounds after delivering & \cellcolor{ForestGreen!12}0.554 & \cellcolor{ForestGreen!23}0.608 & \cellcolor{ForestGreen!29}0.783 & \cellcolor{ForestGreen!24}0.717 & \cellcolor{ForestGreen!6}0.705 & \cellcolor{ForestGreen!17}0.673 & 32.1 \\
     & Best-of-10~\cite{gu2025blendergym,yin2026vision} & independent runs; keeps the best DINOv3 match to the input photos & \cellcolor{ForestGreen!6}0.502 & \cellcolor{ForestGreen!6}0.531 & \cellcolor{ForestGreen!7}0.740 & \cellcolor{ForestGreen!6}0.682 & \cellcolor{BrickRed!6}0.677 & \cellcolor{ForestGreen!6}0.626 & 47.7 \\
    \midrule
    Organization & Planner + worker~\cite{sun20253d,lu2025ll3m} & a planner writes the plan, a worker carries it out & \cellcolor{BrickRed!6}0.409 & \cellcolor{ForestGreen!8}0.541 & \cellcolor{ForestGreen!7}0.740 & \cellcolor{ForestGreen!7}0.687 & \cellcolor{ForestGreen!24}0.768 & \cellcolor{ForestGreen!6}0.629 & 8.5 \\
     & Worker + critic~\cite{pfaff2026scenesmith,lu2025ll3m,xia2026sage} & a critic compares renders with photos and lists issues & \cellcolor{ForestGreen!6}0.458 & \cellcolor{ForestGreen!8}0.539 & \cellcolor{ForestGreen!6}0.736 & \cellcolor{ForestGreen!6}0.681 & \cellcolor{ForestGreen!24}0.768 & \cellcolor{ForestGreen!8}0.636 & 20.5 \\
     & Per-object builders + assembler~\cite{liu2025worldcraft} & one builder per object; the assembler lists and places them & \cellcolor{BrickRed!6}0.445 & \cellcolor{ForestGreen!26}0.624 & \cellcolor{ForestGreen!10}0.745 & \cellcolor{ForestGreen!31}0.732 & \cellcolor{ForestGreen!22}0.761 & \cellcolor{ForestGreen!14}0.661 & 30.3 \\
     & Per-region refiners~\cite{li2026recursive} & one agent builds the skeleton, one per region refines it & \cellcolor{BrickRed!11}0.352 & \cellcolor{ForestGreen!16}0.577 & \cellcolor{ForestGreen!6}0.728 & \cellcolor{ForestGreen!15}0.701 & \cellcolor{ForestGreen!29}0.788 & \cellcolor{ForestGreen!6}0.629 & 19.5 \\
     & Orchestrator~\cite{liu2025worldcraft,pfaff2026scenesmith} & one agent splits the task and delegates to workers and critics & \cellcolor{ForestGreen!6}0.497 & \cellcolor{ForestGreen!25}0.618 & \cellcolor{ForestGreen!21}0.767 & \cellcolor{ForestGreen!29}0.727 & \cellcolor{ForestGreen!31}0.794 & \cellcolor{ForestGreen!19}0.681 & 45.1 \\
     & Geometry, materials, lighting workers~\cite{he2026seig,wang2026ezblender,liu2026simworlds} & three agents in sequence, one per stage & \cellcolor{BrickRed!6}0.420 & \cellcolor{ForestGreen!8}0.541 & \cellcolor{ForestGreen!6}0.738 & \cellcolor{ForestGreen!9}0.690 & \cellcolor{ForestGreen!19}0.753 & \cellcolor{ForestGreen!6}0.628 & 10.3 \\
    \midrule
    Instructions & Modeling instructions~\cite{lu2025ll3m,sun20253d} & modeling guidelines from open-source Blender skills~\cite{scenario2026skills,tran20263dvizpromax,majidmanzarpour2026blendergameskills} & \cellcolor{BrickRed!6}0.395 & \cellcolor{ForestGreen!6}0.509 & \cellcolor{BrickRed!9}0.709 & \cellcolor{BrickRed!6}0.670 & \cellcolor{ForestGreen!20}0.754 & \cellcolor{ForestGreen!6}0.608 & 6.2 \\
     & Plan, then work~\cite{yin2026vision,lu2025ll3m} & single-agent counterpart of planner + worker & \cellcolor{BrickRed!10}0.360 & \cellcolor{ForestGreen!6}0.507 & \cellcolor{BrickRed!10}0.707 & \cellcolor{BrickRed!6}0.672 & \cellcolor{ForestGreen!29}0.788 & 0.607 & 6.7 \\
     & Work, then self-review~\cite{yin2026vision} & single-agent counterpart of worker + critic & \cellcolor{ForestGreen!6}0.462 & \cellcolor{ForestGreen!10}0.548 & \cellcolor{ForestGreen!7}0.740 & \cellcolor{ForestGreen!8}0.687 & \cellcolor{ForestGreen!17}0.744 & \cellcolor{ForestGreen!7}0.636 & 24.3 \\
     & One object at a time~\cite{liu2025worldcraft,sun2025layoutvlm} & single-agent counterpart of per-object builders + assembler & \cellcolor{BrickRed!8}0.385 & \cellcolor{ForestGreen!6}0.509 & \cellcolor{BrickRed!20}0.687 & \cellcolor{BrickRed!14}0.646 & \cellcolor{ForestGreen!26}0.777 & \cellcolor{BrickRed!6}0.601 & 5.8 \\
     & Region by region~\cite{li2026recursive} & single-agent counterpart of per-region refiners & \cellcolor{BrickRed!10}0.360 & \cellcolor{BrickRed!6}0.492 & \cellcolor{BrickRed!15}0.696 & \cellcolor{BrickRed!9}0.656 & \cellcolor{ForestGreen!16}0.739 & \cellcolor{BrickRed!6}0.589 & 5.7 \\
     & Geometry, materials, lighting~\cite{liu2026simworlds,he2026seig} & single-agent counterpart of the three stage workers & \cellcolor{BrickRed!12}0.347 & \cellcolor{BrickRed!6}0.495 & \cellcolor{BrickRed!14}0.699 & \cellcolor{BrickRed!9}0.656 & \cellcolor{ForestGreen!11}0.722 & \cellcolor{BrickRed!6}0.584 & 5.3 \\
    \midrule
    Tools & Reference geometry~\cite{li2026legoanything} & metric point cloud and per-photo depth from BLASt3R~\cite{leroy2026blast3r} & \cellcolor{ForestGreen!40}0.800 & \cellcolor{ForestGreen!15}0.571 & \cellcolor{ForestGreen!32}0.790 & \cellcolor{ForestGreen!7}0.686 & \cellcolor{ForestGreen!6}0.701 & \cellcolor{ForestGreen!26}0.710 & 11.8 \\
     & Segmentation~\cite{li2026legoanything,ma2026rest3d} & CropFormer~\cite{qi2022cropformer} and SAM~3~\cite{carion2026sam3} to find and locate objects & \cellcolor{ForestGreen!21}0.636 & \cellcolor{ForestGreen!7}0.534 & \cellcolor{ForestGreen!21}0.768 & \cellcolor{BrickRed!7}0.659 & \cellcolor{ForestGreen!26}0.777 & \cellcolor{ForestGreen!17}0.675 & 17.6 \\
     & Render check~\cite{li2026legoanything} & compares renders with SAM~3 and MoGe-3~\cite{kong2026moge3} priors of the photo & \cellcolor{ForestGreen!30}0.707 & \cellcolor{ForestGreen!17}0.580 & \cellcolor{ForestGreen!33}0.790 & \cellcolor{ForestGreen!10}0.692 & \cellcolor{ForestGreen!28}0.783 & \cellcolor{ForestGreen!27}0.711 & 32.0 \\
     & Retrieval~\cite{yang2024holodeck,hu2024scenecraft,yang2026sceneweaver} & search of the Objaverse~\cite{deitke2023objaverse} assets curated by Holodeck~\cite{yang2024holodeck} & \cellcolor{BrickRed!11}0.351 & \cellcolor{BrickRed!6}0.497 & \cellcolor{BrickRed!6}0.719 & \cellcolor{ForestGreen!6}0.677 & \cellcolor{BrickRed!23}0.599 & \cellcolor{BrickRed!10}0.569 & 13.3 \\
     & Generation~\cite{pfaff2026scenesmith,yin2026vision,xia2026sage} & images by Qwen-Image 2.1~\cite{wu2025qwenimage}, meshes by Hunyuan3D 2.1~\cite{hunyuan3d2025hunyuan3d21} & \cellcolor{ForestGreen!6}0.460 & \cellcolor{ForestGreen!23}0.608 & \cellcolor{ForestGreen!15}0.755 & \cellcolor{ForestGreen!30}0.729 & \cellcolor{ForestGreen!12}0.726 & \cellcolor{ForestGreen!12}0.655 & 91.8 \\
     & Layout solver~\cite{yang2024holodeck,sun2025layoutvlm,hu2024scenecraft,liu2025worldcraft} & layout constraints placed by the SceneCraft~\cite{hu2024scenecraft} solver & \cellcolor{BrickRed!6}0.434 & \cellcolor{BrickRed!6}0.487 & \cellcolor{BrickRed!6}0.718 & \cellcolor{BrickRed!6}0.663 & \cellcolor{BrickRed!6}0.673 & \cellcolor{BrickRed!6}0.595 & 5.2 \\
     & Geometry check~\cite{xia2026sage,pfaff2026scenesmith,yang2026sceneweaver} & reports interpenetrating and unsupported objects & \cellcolor{BrickRed!13}0.338 & \cellcolor{BrickRed!6}0.491 & \cellcolor{BrickRed!15}0.697 & \cellcolor{BrickRed!6}0.665 & \cellcolor{ForestGreen!45}\textbf{0.845} & 0.607 & 5.7 \\
    \midrule
    Combination & Ref. geometry + render check & built from the reference geometry, checked by render check & \cellcolor{ForestGreen!43}0.826 & \cellcolor{ForestGreen!18}0.585 & \cellcolor{ForestGreen!35}0.795 & \cellcolor{ForestGreen!11}0.694 & \cellcolor{ForestGreen!34}0.806 & \cellcolor{ForestGreen!35}0.741 & 25.9 \\
     & Per-object builders + generation & builders generate their objects' shapes & \cellcolor{ForestGreen!15}0.583 & \cellcolor{ForestGreen!32}0.649 & \cellcolor{ForestGreen!41}0.806 & \cellcolor{ForestGreen!45}\textbf{0.758} & \cellcolor{ForestGreen!17}0.746 & \cellcolor{ForestGreen!26}0.708 & 219.5 \\
     & Ref. geo. + obj. builders + geo. check & builders measure from ref. geometry; check after each placement & \cellcolor{ForestGreen!45}\textbf{0.840} & \cellcolor{ForestGreen!45}\textbf{0.710} & \cellcolor{ForestGreen!45}\textbf{0.814} & \cellcolor{ForestGreen!41}0.750 & \cellcolor{ForestGreen!30}0.791 & \cellcolor{ForestGreen!45}\textbf{0.781} & 69.2 \\
    \midrule
    Reference & BLASt3R~\cite{leroy2026blast3r} + HY-World 2.0~\cite{hy2026hyworld20} & non-agentic open-source sparse 3DGS pipeline & 0.766 & -- & 0.866 & 0.850 & -- & -- & -- \\
     & BLASt3R~\cite{leroy2026blast3r} (point cloud) & point cloud predicted with the given cameras & 0.880 & -- & -- & -- & -- & -- & -- \\
    \bottomrule
  \end{tabular}}
  \vspace{-0.5cm}
\end{table*}

\subsection{Experiment Setup}
\label{sec:exp_setup}

\para{Implementation.} The agent works in its own sandboxed workspace with a shell, Python and a running Blender instance controlled through the Blender MCP server~\cite{ahujasid2025blendermcp}. The workspace holds the input photos and a camera file with the intrinsics and the poses, and the open Blender scene has one camera per photo at its pose. The task prompt asks the agent to model the room and every visible object at real scale, with descriptive names, the parts of an object grouped under one parent, and lights and render settings for Cycles; the saved scene is the deliverable. When applied, a harness component adds its instructions to the user prompt and loads its \emph{skill}, a folder of instructions and scripts that the agent reads when needed, and its MCP server into the agent's tools.

\para{Base models.} We evaluate nine base models in three tiers: closed frontier models (GPT-6 Astra, Claude Opus 5.5, Gemini 4 Argon), large open-weight models (GLM 5.3 Flash, Kimi K3.1 Pro, DeepSeek V4.1 Flash 1017, Qwen3.8 Flash), and open-weight models that run on consumer hardware (Qwen3.8 27B, Gemma 4 31B). All of them run in the same default harness. We evaluate closed frontier models with three thinking levels each, and the highest thinking level for open-weight models.

\para{Scenes and input settings.} The base models are compared on 20 real scenes, 5 from each category with the sparse input setting (\cref{sec:data}). The harness study is conducted on 8 of them (2 in each category). On these 8 scenes, we further vary the input density from a single view to 50 views to compare agents with non-agentic methods. We additionally use 8 synthetic scenes from Physicl~\cite{physicl2026} to validate our harness study. Please refer to the supplemental material for more details.

\para{Protocol and reference.} Every configuration runs once per scene, until the agent delivers its scene, with no time or token limit. As references, we report non-agentic reconstruction methods~\cite{leroy2026blast3r,hy2026hyworld20,kerbl20233dgs,wang2026pi3} that produce 3D Gaussians or point clouds from the same photos, on the aspects they can be scored on. Their details are in the supplemental material. For the judgments of the base models, 32 humans made 715 pairwise comparisons, and two VLM judges, GPT-6 Astra and Claude Opus 5.5 at high thinking, judged every pair of configurations on every scene from both sides (8,400 comparisons); the choices of the two VLM judges enter one VLM Elo fit with equal weight.

\subsection{Benchmarking Base Models}
\label{sec:exp_models}

\para{Which base model reconstructs best?} We report the scores and perceptual study results of 15 base model setups in \cref{tab:base_models}. \bench{} clearly ranks the models: the overall score increases with the thinking level for each closed model, and at high thinking every closed model outperforms every open-weight model. It also provides evaluations across multiple aspects, revealing each model's strengths and weaknesses. For example, GPT-6 Astra is best at object matching and visual fidelity, while Claude Opus 5.5 is best at the correctness of geometry, layout, and physical stability. \cref{fig:teaser} (bottom left) plots the overall score and cost of the base models, which shows that GPT-6 Astra has the highest cost-effectiveness among the closed models.

\para{How do agents compare with non-agentic reconstruction?} The non-agentic methods in \cref{tab:base_models} fit or predict Gaussians or points from the photos and score higher than every base model in the default harness on geometry, layout and visual fidelity. Their output, however, is not a structured scene with separate objects that can be edited or simulated. Agents deliver such a structured scene, but model the scene by reasoning and writing code rather than by fitting to the photos, which leaves them worse than the non-agentic methods in geometry and visual fidelity. We further analyze in \cref{tab:density} how the density of the input views affects the geometry and visual fidelity of agentic and non-agentic methods. Both kinds of methods benefit from denser input. With 4 views, the agent in the augmented harness (\cref{sec:exp_components}) reaches the best geometry and is close to the non-agentic methods in visual fidelity. With more views, it falls behind the best non-agentic method in both aspects, even though the augmented harness includes non-agentic tools.

\para{Do \bench{} scores agree with human and VLM perception?} For every question, the Spearman correlation of both the human and the VLM Elo with the corresponding metric is at least 0.95, which further supports metrics on the perceptual aspects. The supplemental material analyzes these correlations and the contribution of each aspect to the overall judgments.
In \cref{fig:main_visual}, reconstructions that reproduce the appearance of the scene more faithfully receive higher visual fidelity scores. A similar color alone does not mean high visual fidelity. For example, Claude Opus 5.5 (xhigh) imitates the tone of the first scene by modeling the white walls and cabinets in blue, and scores lower.

\providecommand{\mlogo}[1]{\raisebox{-0.18em}{\includegraphics[height=0.95em]{fig/logos/#1}}\hspace{0.3em}}
\begin{table}[t]
  \caption{Effect of the number of input views on agentic and non-agentic reconstruction. Evaluated on eight scenes with different input density. The 8-view input is the sparse input of the other experiments with 90\% coverage. Single-view runs are scored with their own evaluation views and observed region; all other runs use those of the 8-view input. Shaded {\setlength{\fboxsep}{1pt}\colorbox{BrickRed!31}{worst}} to {\setlength{\fboxsep}{1pt}\colorbox{ForestGreen!31}{best}} per aspect.}
  \vspace{-.3cm}
  \label{tab:density}
  \centering\footnotesize
  \setlength{\tabcolsep}{2pt}
  \renewcommand{\arraystretch}{0.95}
  \resizebox{\linewidth}{!}{\begin{tabular}{@{}l ccccc ccccc@{}}
    \toprule
    & \multicolumn{5}{c}{\textbf{Geometry}$\uparrow$} & \multicolumn{5}{c}{\textbf{Visual fidelity}$\uparrow$} \\
    \cmidrule(lr){2-6} \cmidrule(l){7-11}
    \textbf{Views (averaged)} & 1 & 4 & 8 & 16 & 50 & 1 & 4 & 8 & 16 & 50 \\
    \midrule
    \mlogo{claude}Claude Opus 5.5 (high) & \cellcolor{BrickRed!13}0.544 & \cellcolor{BrickRed!23}0.464 & \cellcolor{BrickRed!10}0.572 & \cellcolor{BrickRed!5}0.610 & \cellcolor{BrickRed!12}0.555 & \cellcolor{BrickRed!8}0.707 & \cellcolor{BrickRed!31}0.556 & \cellcolor{BrickRed!28}0.578 & \cellcolor{BrickRed!21}0.621 & \cellcolor{BrickRed!27}0.584 \\
    \mlogo{claude}Claude Opus 5.5 (xhigh) & \cellcolor{BrickRed!7}0.591 & \cellcolor{BrickRed!8}0.586 & \cellcolor{ForestGreen!4}0.685 & \cellcolor{ForestGreen!7}0.710 & \cellcolor{ForestGreen!12}0.751 & 0.746 & \cellcolor{BrickRed!18}0.638 & \cellcolor{BrickRed!16}0.651 & \cellcolor{BrickRed!18}0.643 & \cellcolor{BrickRed!13}0.672 \\
    \mlogo{openai}GPT-6 Astra (high) & \cellcolor{BrickRed!24}0.450 & \cellcolor{BrickRed!31}0.394 & \cellcolor{BrickRed!24}0.451 & \cellcolor{BrickRed!18}0.506 & \cellcolor{BrickRed!17}0.510 & \cellcolor{BrickRed!3}0.742 & \cellcolor{BrickRed!20}0.626 & \cellcolor{BrickRed!13}0.673 & \cellcolor{BrickRed!13}0.672 & \cellcolor{BrickRed!14}0.670 \\
    \mlogo{openai}GPT-6 Astra (max) & \cellcolor{BrickRed!10}0.567 & \cellcolor{BrickRed!13}0.543 & \cellcolor{BrickRed!19}0.497 & 0.649 & 0.646 & \cellcolor{ForestGreen!3}0.775 & \cellcolor{BrickRed!11}0.686 & \cellcolor{BrickRed!7}0.712 & \cellcolor{BrickRed!6}0.720 & \cellcolor{BrickRed!7}0.714 \\
    \mlogo{openai}GPT-6 Astra (high) + aug. & \cellcolor{ForestGreen!6}0.702 & \cellcolor{ForestGreen!18}\textbf{0.801} & \cellcolor{ForestGreen!23}0.840 & \cellcolor{ForestGreen!26}0.864 & \cellcolor{ForestGreen!28}0.881 & \cellcolor{ForestGreen!5}0.790 & \cellcolor{BrickRed!8}0.707 & 0.750 & \cellcolor{BrickRed!3}0.737 & 0.768 \\
    \midrule
    BLASt3R + HY-World 2.0 & \cellcolor{ForestGreen!5}0.694 & 0.632 & \cellcolor{ForestGreen!14}0.766 & \cellcolor{ForestGreen!20}0.819 & \cellcolor{ForestGreen!23}0.845 & \cellcolor{ForestGreen!17}\textbf{0.871} & \cellcolor{BrickRed!6}\textbf{0.717} & \cellcolor{ForestGreen!14}\textbf{0.850} & \cellcolor{ForestGreen!22}\textbf{0.903} & \cellcolor{ForestGreen!27}0.935 \\
    BLASt3R + 3DGS & \cellcolor{ForestGreen!20}\textbf{0.815} & \cellcolor{ForestGreen!6}0.701 & \cellcolor{ForestGreen!27}0.873 & \cellcolor{ForestGreen!28}0.886 & \cellcolor{ForestGreen!30}0.901 & 0.757 & \cellcolor{BrickRed!19}0.632 & \cellcolor{ForestGreen!6}0.798 & \cellcolor{ForestGreen!19}0.880 & \cellcolor{ForestGreen!31}\textbf{0.961} \\
    BLASt3R (point cloud) & \cellcolor{ForestGreen!19}0.811 & \cellcolor{ForestGreen!17}0.791 & \cellcolor{ForestGreen!28}\textbf{0.880} & \cellcolor{ForestGreen!31}\textbf{0.908} & \cellcolor{ForestGreen!31}\textbf{0.909} & \multicolumn{5}{c}{--} \\
    $\pi^3$X (point cloud) & \cellcolor{ForestGreen!6}0.700 & \cellcolor{ForestGreen!9}0.724 & \cellcolor{ForestGreen!24}0.847 & \cellcolor{ForestGreen!29}0.892 & \cellcolor{ForestGreen!31}0.908 & \multicolumn{5}{c}{--} \\
    \bottomrule
  \end{tabular}}
  \vspace{-0.5cm}
\end{table}

\subsection{Effect of Harness Components}
\label{sec:exp_components}

\para{Which harness components are effective?} Because every component is added alone to the default harness and every reconstruction is scored on five aspects, \cref{tab:components} shows not only whether a component helps but also where it acts. \comp{Keep improving}, which lets the agent continue for more rounds after it delivers, increases both the cost and the scores. A component is worth its cost when it improves on one or more aspects more than \comp{keep improving} would have at the same cost (detailed in the supplemental material). With this standard, only a few components are effective: \comp{reference geometry} and the \comp{render check}, which give the agent priors for measuring the scene, improve geometry and layout scores; \comp{per-object builders and assembler} improves object matching and visual fidelity; and the \comp{geometry check} improves physical stability. Most other components have similar or lower cost-effectiveness than the trivial \comp{keep improving}.

\para{Do effective components combine?} Combining components that target the same aspect (\cref{tab:components}, bottom) still improves on the corresponding aspects, but with diminishing returns. For example, \comp{reference geometry} with the \comp{render check} reaches higher geometry and layout scores than applying them individually, and the same holds for \comp{per-object builders} with \comp{generation} on object matching and visual fidelity. Components that target complementary aspects complement each other. The combination of \comp{reference geometry}, \comp{per-object builders} and \comp{geometry check} improves every aspect over the default harness and reaches the best overall score of all harnesses. We call this combination the \emph{augmented harness} in this paper. With the augmented harness, the geometry score rises into the range of the non-agentic references, while its layout and visual fidelity remain below HY-World. In \cref{fig:main_visual}, the augmented harness visibly brings the reconstruction of GPT-6 Astra (high) closer to the photos in both scenes, achieving the highest visual fidelity among the agentic methods.

\begin{table}[t]
  \caption{Default vs.\ augmented harness under other scene types, input settings, and base models. \bench{}'s finding on harness results in the augmented harness that improves the score in other reconstruction setups.}
  \vspace{-.3cm}
  \label{tab:generalization}
  \centering\footnotesize
  \setlength{\tabcolsep}{4pt}
  \resizebox{\linewidth}{!}{\begin{tabular}{@{}llll cc@{}}
    \toprule
    \textbf{Scenes} & \textbf{Views} & \textbf{Base model} & \textbf{Harness} & \textbf{Overall} & \textbf{Cost (\$)} \\
    \midrule
    \multirow{2}{*}{synthetic} & \multirow{2}{*}{12} & \multirow{2}{*}{GPT-6 Astra (high)} & default & 0.756 & 5.6 \\
     & & & augmented & \textbf{0.863} & 52.9 \\
    \midrule
    \multirow{2}{*}{real} & \multirow{2}{*}{1} & \multirow{2}{*}{GPT-6 Astra (high)} & default & 0.633 & 3.9 \\
     & & & augmented & \textbf{0.722} & 51.3 \\
    \midrule
    \multirow{2}{*}{real} & \multirow{2}{*}{50} & \multirow{2}{*}{GPT-6 Astra (high)} & default & 0.635 & 5.5 \\
     & & & augmented & \textbf{0.791} & 72.5 \\
    \midrule
    \multirow{2}{*}{real} & \multirow{2}{*}{8} & \multirow{2}{*}{Claude Opus 5.5 (high)} & default & 0.632 & 14.1 \\
     & & & augmented & \textbf{0.761} & 80.9 \\
    \midrule
    \multirow{2}{*}{real} & \multirow{2}{*}{8} & \multirow{2}{*}{Qwen3.8 27B (xhigh)} & default & 0.301 & 3.4 \\
     & & & augmented & \textbf{0.413} & 14.5 \\
    \bottomrule
  \end{tabular}}
  \vspace{-0.5cm}
\end{table}

\para{Do the harness findings generalize?} As shown in \cref{tab:generalization} and \cref{fig:teaser} (bottom right), the augmented harness also improves the overall score over the default harness with other base models, on synthetic scenes and with dense and single-view input, i.e., in every tested setting. The task setups and their evaluation are detailed in the supplemental material. 

\para{Limitations and future work.} \bench{} does not yet annotate the articulation, deformation, materials and lighting of real scenes, nor score them, although editing and simulation depend on them as well. We will extend \bench{} with these aspects to create a more complete benchmark for agentic reconstruction. We release the code and data, together with an arena on private scenes, and will keep \bench{} up to date with the latest models and methods.

\section{Conclusion}
\label{sec:conclusion}

\bench{} is a comprehensive benchmark for agentic scene reconstruction. It provides annotated real 3D scenes with metrics on five aspects of the reconstructed scene, thus giving a clear overall and per-aspect view of an agent's reconstruction capability. \bench{} also makes the effects of a harness measurable component by component, enabling us to find an augmented harness that combines the benefits of its components and improves various base models across scenes and input settings. As agentic systems become increasingly involved in 3D reconstruction, \bench{} will serve as a long-term systematic benchmark for understanding what agents can do and for developing the next generation of agentic systems. 
\section*{Acknowledgements}
\label{sec:acknowledgements}
{\small This work was funded by AUDI AG. This work was also supported by the ERC Starting Grant SpatialSem (101076253) and the ERC Consolidator Grant Gen3D (101171131).\par}

{
    \small
    \bibliographystyle{ieeenat_fullname}
    \bibliography{main}
}

\clearpage
\setcounter{page}{1}
\maketitlesupplementary
\setcounter{section}{0}\setcounter{table}{0}\setcounter{figure}{0}\setcounter{equation}{0}
\renewcommand{\thesection}{A.\arabic{section}}
\renewcommand{\thetable}{A.\arabic{table}}
\renewcommand{\thefigure}{A.\arabic{figure}}
\renewcommand{\theequation}{A.\arabic{equation}}

In this material, we first describe the details of the view selection, the annotation, and the scenes of the data in \cref{sec:supp_data}. \cref{sec:supp_metrics} details the implementation of the metrics, validates them with controlled tests, describes the coverage of physical stability, and analyzes the perceptual study. \cref{sec:supp_methods} provides the price list used for the cost, together with the implementation details of the default harness, the harness components, and non-agentic references. \cref{sec:supp_results} shows additional experiment results including detailed analysis of components, the run-to-run variance, more visual results, and the newly released base models.

\section{Data}
\label{sec:supp_data}
\subsection{Views and Input Settings}
\label{sec:supp_views}
\para{Object coverage.} For each annotated object $o_i$ of the ground-truth mesh, we uniformly sample a point cloud $\mathcal{X}_i$ and project it into the photos. The visible points in a photo $I_j$, denoted as $\mathcal{X}_{ij}\subseteq\mathcal{X}_i$, are the points that project into the camera without being blocked by the mesh. Let $\mathcal{V}$ be the candidate views and $\bar{\mathcal{X}}_i=\bigcup_{v_j\in\mathcal{V}}\mathcal{X}_{ij}$ the part of $o_i$ that any candidate sees. The object coverage of a set of views $\mathcal{J}\subseteq\mathcal{V}$ is the mean visible ratio over the objects $o_i\in\mathcal{O}$,
\vspace{-0.2cm}
\begin{equation}
  C(\mathcal{J})=\frac{1}{|\mathcal{O}|}\sum_{o_i\in\mathcal{O}}\frac{\big|\bigcup_{v_j\in\mathcal{J}}\mathcal{X}_{ij}\big|}{|\bar{\mathcal{X}}_i|}.
  \label{eq:coverage}
  \vspace{-0.2cm}
\end{equation}

\para{Input views.} Starting from the DSLR photos as the candidate photos of each scene, we build an ordered list $\mathcal{J}$ of views greedily by object coverage: each next view adds the most object surface that the previous views have not seen,
\vspace{-0.2cm}
\begin{equation}
  v^\ast=\operatorname*{arg\,max}_{v_j\in\mathcal{V}\setminus\mathcal{J}}\;C(\mathcal{J}\cup\{v_j\})-C(\mathcal{J}).
  \label{eq:greedy}
  \vspace{-0.2cm}
\end{equation}
Every input setting takes the first photos of this list. The \emph{sparse input}, our main setting, stops once $C(\mathcal{J})\ge0.9$, which gives 8 views per scene on average. The single-view input is the first photo in the list, with the mean coverage of 0.390. For the study of the input density, we take about $\nicefrac{1}{2}$, $2$ and $6.25$ times as many photos as the sparse input, \ie, 4, 16 and 50 views on average, which reach an object coverage of 0.795, 0.977 and 0.997. For the synthetic scenes, we render candidate photos along camera paths through the rooms and select the input views in the same way until $C(\mathcal{J})\ge0.9$, resulting in 12 views per scene on average.

\para{Evaluation views.} The evaluation views $\mathcal{V}_\text{eval}$ are selected from the remaining photos with the same greedy method, with the coverage $C_\text{in}$ defined as in \cref{eq:coverage} but with $\bar{\mathcal{X}}_i$ replaced by the part of $o_i$ visible in the sparse input, $\bigcup_{v_k\in\mathcal{V}_\text{in}}\mathcal{X}_{ik}$, so that the evaluation views cover what the input shows. To keep the evaluation views away from the inputs, the gain of each candidate view $v_j$ is multiplied by $1-\mathrm{sim}_j$, where
\vspace{-0.2cm}
\begin{equation}
  \resizebox{0.85\linewidth}{!}{$\displaystyle\mathrm{sim}_j=\max_{v_k\in\mathcal{V}_\text{in}}\exp\!\Big(-\big(\Delta t_{jk}/0.3\,\text{m}\big)^2-\big(\Delta\theta_{jk}/20^\circ\big)^2\Big)$}
  \label{eq:near}
  \vspace{-0.2cm}
\end{equation}
measures how close view $v_j$ is to the nearest input view $v_k$ in camera position $\Delta t_{jk}$ and viewing direction $\Delta\theta_{jk}$, \ie, each step selects the view that maximizes $(1-\mathrm{sim}_j)\big(C_\text{in}(\mathcal{J}\cup\{v_j\})-C_\text{in}(\mathcal{J})\big)$. Evaluation views are added until a coverage of $0.95$. All input densities from 4 to 50 views are scored on the evaluation views and the observable range $\Omega$ of the sparse input, that is, the 8-view setup, so that their scores are comparable.

\para{Single view.} The evaluation views of the single-view input are selected in the same way, with the coverage defined on the surfaces visible in the single input photo, until a coverage of $0.95$ or at most six views. Since the scale of the scene cannot be recovered from one photo, we first scale the delivered scene about the input camera center to match the ground-truth depth of the input photo. The observable range $\Omega$ is the region seen by the input photo. We mask each evaluation photo to the pixels that show this region and compute layout and visual fidelity only inside the mask; object matching considers only the objects visible in the evaluation photos.

\begin{table*}[t]
  \caption{Statistics of the 20 real and 8 synthetic scenes per category: mean (min--max). Objects are all annotated objects of the scene, including the building structure. $|\mathcal{O}_\text{match}|$ and $|\mathcal{O}_\text{sim}|$ are the objects scored in object matching and simulated for physical stability, $|\mathcal{O}_\text{match}|$/m$^2$ is the number of objects in $\mathcal{O}_\text{match}$ per floor area, and masks are the object masks on the evaluation photos. Views are those of the sparse setting. The real scenes have, on average, more objects and higher object density.}
  \vspace{-.3cm}
  \label{tab:supp_scene_stats}
  \centering\footnotesize
  \setlength{\tabcolsep}{4pt}
  \begin{tabular}{@{}l cccccccc@{}}
    \toprule
    \textbf{Category} & \textbf{Rooms} & \textbf{Objects} & $|\mathcal{O}_\text{match}|$ & $|\mathcal{O}_\text{match}|$/m$^2$ & $|\mathcal{O}_\text{sim}|$ & \textbf{Masks} & \textbf{Input views} & \textbf{Eval.\ views} \\
    \midrule
    \multicolumn{9}{@{}l}{\emph{Real (ScanNet++)}} \\
    Single room, simple   & 1 & 82 (29--176) & 49 (18--93) & 3.1 (0.9--7.9) & 25 (3--81) & 164 (38--302) & 5 (3--7) & 7 (4--16)  \\
    Single room, complex  & 1 & 111 (65--151) & 97 (43--136) & 10.8 (4.6--20.0) & 67 (28--117) & 401 (92--613) & 8 (4--12) & 12 (4--24)  \\
    Multi-room, simple    & 2.8 (2--4) & 145 (83--179) & 94 (57--122) & 2.6 (1.6--3.8) & 51 (35--68) & 259 (151--344) & 9 (7--11) & 12 (9--16)  \\
    Multi-room, complex   & 2 & 129 (97--176) & 99 (70--133) & 6.6 (2.7--9.9) & 70 (38--101) & 300 (211--401) & 8 (7--10) & 12 (9--15)  \\
    \midrule
    All                   & 1.7 (1--4) & 117 (29--179) & 85 (18--136) & 5.8 (0.9--20.0) & 53 (3--117) & 281 (38--613) & 8 (3--12) & 11 (4--24)  \\
    Harness study (8)     & 1.8 (1--4) & 116 (29--176) & 86 (19--136) & 6.3 (0.9--20.0) & 54 (10--117) & 279 (48--613) & 8 (4--10) & 9 (4--12)  \\
    \midrule
    \multicolumn{9}{@{}l}{\emph{Synthetic (Physicl)}} \\
    Single room, simple   & 1 & 62 (60--65) & 44 (41--48) & 1.8 (1.3--2.4) & 28 (25--32) & 256 (220--292) & 8 (6--11) & 12 (12--13)  \\
    Single room, complex  & 1 & 93 (77--109) & 60 (48--71) & 2.4 (2.1--2.6) & 42 (33--50) & 396 (273--519) & 12 & 14 (12--15)  \\
    Multi-room, simple    & 2 & 61 (56--66) & 36 (32--41) & 0.9 (0.7--1.1) & 24 (17--32) & 236 (204--268) & 14 (14--15) & 18 (12--25)  \\
    Multi-room, complex   & 2 & 83 (64--102) & 56 (47--66) & 1.3 (1.1--1.4) & 45 (41--49) & 334 (216--452) & 14 (12--17) & 15 (12--18)  \\
    \midrule
    All                   & 1.5 (1--2) & 75 (56--109) & 49 (32--71) & 1.6 (0.7--2.6) & 35 (17--50) & 306 (204--519) & 12 (6--17) & 15 (12--25)  \\
    \bottomrule
  \end{tabular}
  \vspace{-0.5cm}
\end{table*}

\subsection{Annotations}
\label{sec:supp_annotations}
In addition to the photos and the laser scan, we provide object-level annotations for object matching and physical stability. We first use CropFormer~\cite{qi2022cropformer} to generate 2D instance mask candidates for each evaluation photo, and assign them to the 3D instances of the scan by matching their projections, which gives the mask $M_{ij}$ of each object $o_i$ in each photo. Human annotators then check and edit the masks and instances in a web viewer. Each object is further labeled with its physical role, which defines the subsets $\mathcal{O}_\text{match}$ and $\mathcal{O}_\text{sim}$ of the objects $\mathcal{O}$. The roles are proposed by a VLM and reviewed by annotators. The building structure, such as walls and floors, is excluded from object matching; everything that does not rest freely under gravity, such as the structure and mounted objects like paintings and ceiling lamps, is excluded from the physical simulation. \cref{tab:supp_scene_stats} summarizes the annotations.

\subsection{Scenes}
\label{sec:supp_scenes}
We select the 20 real ScanNet++~\cite{yeshwanth2023scannet++} scenes by hand, 5 in each category introduced in \dcref{sec:data}{Sec.~3.2}. The harness study uses 8 of them, two per category. We further manually select eight synthetic scenes with the same grouping from Physicl~\cite{physicl2026}, a concurrent dataset of artist-created indoor scenes with exact object instances; we use its scene meshes as ground truth and render the object masks from the instance IDs. \cref{tab:supp_scene_stats} summarizes the scenes. Multi-room scenes span two to four rooms, and complex scenes have a higher object density. The real scenes are clearly more challenging than the synthetic ones, with more objects per scene and a higher object density.

\section{Metrics}
\label{sec:supp_metrics}
\subsection{Metric Details}
\label{sec:supp_metric_impl}
\para{Geometry.} A point belongs to the observable range $\Omega$ if the laser scanner observed it and at least one input photo sees it. We crop both the ground truth and the reconstruction with $\Omega$ to avoid comparing against unknown regions. We apply the tolerance of 3\,cm to ground-truth points and 10\,cm to the reconstructed points, so that reconstructed surfaces slightly in front of or behind the real ones are still evaluated rather than removed.

\begin{figure}[t]
  \centering
  \includegraphics[width=\linewidth]{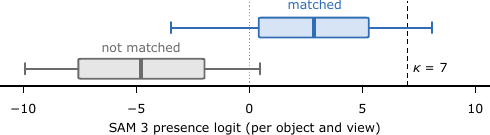}
  \vspace{-.7cm}
  \caption{Distribution of the SAM~3 logits $\ell_{ij}$. The dashed line marks $\kappa=7$, about the 90th percentile of the matched objects.}
  \label{fig:supp_logit_box}
  \vspace{-0.5cm}
\end{figure}

\para{Object matching.} SAM~3 reports a logit $\ell_{ij}$ for each object and view, which is positive when the object is found in the rendering. \cref{fig:supp_logit_box} shows the distribution of this logit. We normalize the logits by $\kappa=7$ in \dcref{eq:objects}{Eq.~(3)}, which is about the 90th percentile of the logits of all matched objects over all evaluation views. An object above $\kappa$ is thus reconstructed as recognizably as the best 10\% of the matched objects and receives the full score. The threshold $\rho_{ic}\ge0.4$ for assigning a part to an object is chosen on synthetic scenes. We perturb the objects and match them back to the original scene, then search for the smallest threshold at which no part is assigned to a wrong object.

\para{Layout and visual fidelity.} We use DINOv3~\cite{simeoni2025dinov3} ViT-L/16 and take the features of its last layer. Photos and renderings are resized to $448\times672$ pixels, which gives a grid $\mathcal{Q}$ of $28\times42$ patch tokens for layout; visual fidelity compares the class tokens. When evaluating single-view reconstructions, pixels that are masked out in a photo are copied from the photo into the rendering, so that they do not affect the scores.

\para{Physical stability.} Each simulated object is decomposed into convex pieces with CoACD~\cite{wei2022coacd} (concavity threshold 0.05, at most 24 pieces per part) and simulated in MuJoCo~\cite{todorov2012mujoco} with a time step of 2\,ms, a friction coefficient of 0.6 and a density of 500\,kg/m$^3$. To prevent two interpenetrating objects from both becoming unstable, we exclude the objects that an object interpenetrates by more than 1\,cm from its simulation when we simulate it alone. An interpenetration thus affects the result only once. As an example, an object on a table that intersects the tabletop makes only itself unstable, not the table as well. Each object in $\mathcal{O}_\text{sim}$ is simulated alone for 10\,s under gravity with all other objects held static so that unstable objects that fly around won't affect other stable objects. An object is stable if its centroid moves less than 5\,cm. A reconstruction that is empty or has no object matched to $\mathcal{O}_\text{sim}$ scores 0.

\begin{figure*}[t]
  \centering
  \vspace{0.25cm}
  \includegraphics[width=\linewidth]{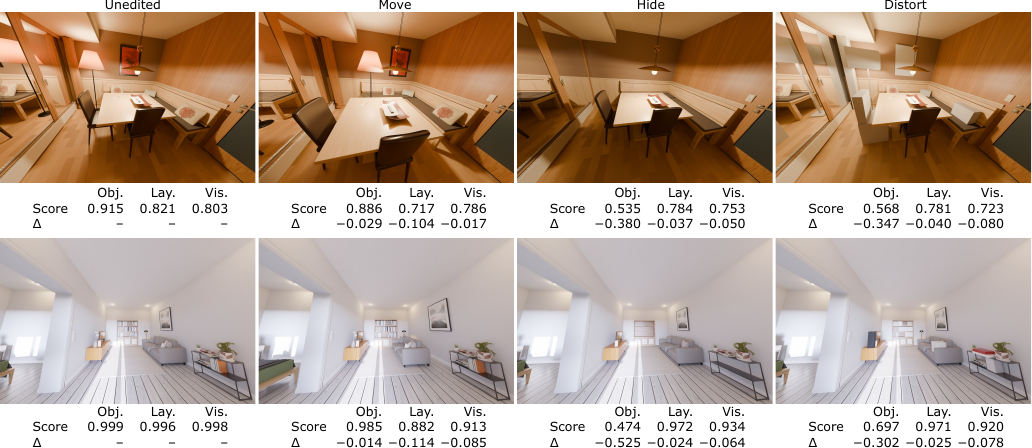}
  \vspace{-.7cm}
  \caption{Controlled metric tests. A reconstruction is edited and re-evaluated: about 50\% of the matched objects are moved (\emph{move}), removed (\emph{hide}), or replaced by boxes of their size (\emph{distort}). \textbf{Top:} reconstruction of a real scene by GPT-6 Astra (high) with the augmented harness. \textbf{Bottom:} ground-truth scene of a synthetic scene, evaluated as a reconstruction. Below each image are the scores over all evaluation views and their change $\Delta$ from the unedited scene. Our scores respond differently to each type of edit.}
  \label{fig:supp_metric_test}
  \vspace{-0.5cm}
\end{figure*}

\subsection{Controlled Metric Tests}
\label{sec:supp_metric_test}
To test whether our perceptual metrics (objects, layout, visual fidelity) respond to the errors they target, we edit two scenes in a controlled manner and evaluate the edited scenes using these metrics. The real case is the reconstruction of GPT-6 Astra (high) with the augmented harness on a real scene; the synthetic case is the ground-truth synthetic scene, used as if it were a reconstruction. We apply three edits to about 50\% of the matched objects: \emph{move} moves objects rigidly to other places in the room, \emph{hide} removes randomly chosen objects, and \emph{distort} replaces objects with boxes of their size. 
The result is shown in \cref{fig:supp_metric_test}.
Object matching drops sharply when objects are hidden or distorted, by more than 0.3 in all cases, but by at most 0.03 when they are moved. Layout drops by about 0.1 when objects are moved, but by at most 0.04 when they are hidden or distorted. Visual fidelity behaves differently from both: all three edits lower it, but by less than layout drops for move and less than object matching drops for hide and distort, reflecting the overall visual similarity.

\subsection{Coverage of Physical Stability}
\label{sec:supp_phys_coverage}
Physical stability measures the quality of the reconstructed scene itself and reflects the applicability of the scene to simulation, as well as agents' capability of physical and spatial reasoning. It does not measure whether the reconstruction agrees with the input photos. Physical stability is therefore computed over the reconstructed objects that are matched to $\mathcal{O}_\text{sim}$, rather than the whole set of $\mathcal{O}_\text{sim}$, which results in object matching dominating the score. 

\cref{tab:supp_phys_coverage} reports again the physical stability and object matching for the base models, together with the number and the coverage of the matched objects in $\mathcal{O}_\text{sim}$. The result shows that agents do not naturally gain an advantage in physical stability when they build fewer objects. GLM 5.3 Flash and DeepSeek V4.1 Flash 1017 match a similar number of objects as Claude Opus 5.5 (low) and reach a much lower physical stability score. Claude Opus 5.5 (xhigh) and GPT-6 Astra (high) match the same number of objects, and Claude Opus 5.5 (xhigh) is clearly better at physical stability. In each case, the physical stability score faithfully reflects the difference in agents' capabilities.

\providecommand{\mlogo}[1]{\raisebox{-0.18em}{\includegraphics[height=0.95em]{fig/logos/#1}}\hspace{0.3em}}
\begin{table}[t]
  \caption{Physical stability and its coverage for the base models of \dcref{tab:base_models}{Tab.~3}. Matched is the mean number of objects in $\mathcal{O}_\text{sim}$ that are matched per scene, and coverage is the mean ratio of matched objects in $\mathcal{O}_\text{sim}$. Cells are shaded from {\setlength{\fboxsep}{1pt}\colorbox{BrickRed!31}{worst}} to {\setlength{\fboxsep}{1pt}\colorbox{ForestGreen!31}{best}} within each column.}
  \vspace{-.3cm}
  \label{tab:supp_phys_coverage}
  \centering\footnotesize
  \setlength{\tabcolsep}{4pt}
  \resizebox{\linewidth}{!}{\begin{tabular}{@{}ll cccc}
    \toprule
    \textbf{Model} & \textbf{Thinking} & \textbf{Phys.} & \textbf{Obj.} & \textbf{Coverage} & \textbf{Matched} \\
    \midrule
    \mlogo{openai}GPT-6 Astra & low & \cellcolor{ForestGreen!12}0.661 & 0.315 & \cellcolor{ForestGreen!9}0.552 & \cellcolor{ForestGreen!4}23.4 \\
    \mlogo{openai}GPT-6 Astra & high & \cellcolor{ForestGreen!14}0.681 & \cellcolor{ForestGreen!22}0.488 & \cellcolor{ForestGreen!23}0.721 & \cellcolor{ForestGreen!23}35.5 \\
    \mlogo{openai}GPT-6 Astra & max & \cellcolor{ForestGreen!18}0.708 & \cellcolor{ForestGreen!31}0.572 & \cellcolor{ForestGreen!31}0.816 & \cellcolor{ForestGreen!31}40.3 \\
    \mlogo{claude}Claude Opus 5.5 & low & \cellcolor{ForestGreen!27}0.782 & \cellcolor{BrickRed!28}0.044 & \cellcolor{BrickRed!25}0.131 & \cellcolor{BrickRed!26}4.5 \\
    \mlogo{claude}Claude Opus 5.5 & high & \cellcolor{ForestGreen!27}0.781 & \cellcolor{ForestGreen!17}0.451 & \cellcolor{ForestGreen!19}0.669 & \cellcolor{ForestGreen!12}28.8 \\
    \mlogo{claude}Claude Opus 5.5 & xhigh & \cellcolor{ForestGreen!31}0.812 & \cellcolor{ForestGreen!29}0.556 & \cellcolor{ForestGreen!27}0.762 & \cellcolor{ForestGreen!23}35.5 \\
    \mlogo{gemini}Gemini 4 Argon & low & \cellcolor{ForestGreen!23}0.746 & \cellcolor{ForestGreen!3}0.321 & \cellcolor{ForestGreen!9}0.543 & 22.1 \\
    \mlogo{gemini}Gemini 4 Argon & medium & \cellcolor{ForestGreen!23}0.746 & \cellcolor{ForestGreen!7}0.361 & \cellcolor{ForestGreen!11}0.576 & \cellcolor{ForestGreen!4}23.3 \\
    \mlogo{gemini}Gemini 4 Argon & high & \cellcolor{ForestGreen!29}0.795 & \cellcolor{ForestGreen!9}0.375 & \cellcolor{ForestGreen!13}0.596 & \cellcolor{ForestGreen!5}23.9 \\
    \midrule
    \mlogo{zai}GLM 5.3 Flash & max & \cellcolor{BrickRed!18}0.426 & \cellcolor{BrickRed!29}0.033 & \cellcolor{BrickRed!29}0.080 & \cellcolor{BrickRed!27}3.5 \\
    \mlogo{kimi}Kimi K3.1 Pro & max & \cellcolor{ForestGreen!13}0.669 & \cellcolor{BrickRed!11}0.197 & \cellcolor{BrickRed!2}0.413 & \cellcolor{BrickRed!6}16.9 \\
    \mlogo{deepseek}DeepSeek V4.1 Flash 1017 & max & \cellcolor{BrickRed!18}0.424 & \cellcolor{BrickRed!24}0.084 & \cellcolor{BrickRed!17}0.223 & \cellcolor{BrickRed!22}6.8 \\
    \mlogo{qwen}Qwen3.8 Flash & max & 0.552 & \cellcolor{BrickRed!21}0.111 & \cellcolor{BrickRed!12}0.282 & \cellcolor{BrickRed!17}10.3 \\
    \midrule
    \mlogo{qwen}Qwen3.8 27B & xhigh & 0.572 & \cellcolor{BrickRed!24}0.081 & \cellcolor{BrickRed!18}0.219 & \cellcolor{BrickRed!21}7.8 \\
    \mlogo{gemma}Gemma 4 31B & high & \cellcolor{BrickRed!31}0.324 & \cellcolor{BrickRed!31}0.018 & \cellcolor{BrickRed!31}0.054 & \cellcolor{BrickRed!31}1.2 \\
    \bottomrule
  \end{tabular}}
  \vspace{-0.5cm}
\end{table}

\begin{figure}[t]
  \centering
  \vspace{0.2cm}
  \includegraphics[width=\linewidth]{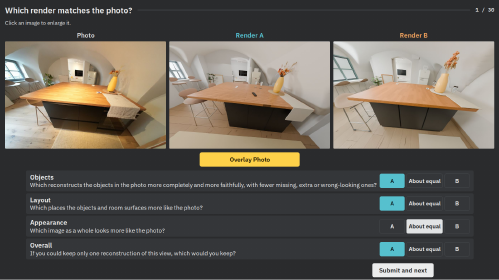}
  \vspace{-.7cm}
  \caption{A screenshot of the user study. Users are shown with evaluation photos and two renderings and are asked to do binary comparisons on four questions.}
  \label{fig:supp_study_screen}
  \vspace{-0.3cm}
\end{figure}

\subsection{Perceptual Study}
\label{sec:supp_perceptual}
\para{Human study.} In each comparison, the participant sees an evaluation photo and the renderings of two reconstructions of the same scene from the same camera, in random left--right order, and answers four questions with A, about equal, or B: which reconstructs the objects in the photo more completely and faithfully (\emph{object}), which places the objects and room surfaces more like the photo (\emph{layout}), which image as a whole looks more like the photo (\emph{appearance}), and which reconstruction the participant would keep (\emph{overall}). \cref{fig:supp_study_screen} shows a screenshot of our study. The pairs are sampled adaptively: we pick the scene with the fewest votes and its least-compared configuration, i.e., the base model, and pair it with the configuration of the closest current rating. 32 participants made 715 comparisons, covering all 20 scenes and 104 of the 105 configuration pairs. For each question, we compute an Elo rating per configuration from the choices with a Bradley--Terry model~\cite{bradley1952rank}, where a tie counts as half a win for each side, as in~\cite{gao20263dcodebench}.

\para{VLM judges.} GPT-6 Astra and Claude Opus 5.5, both at high reasoning effort and without tools, receive the same images and the same four questions. They judge every pair of configurations on every scene, once in each left--right order, which gives 8,400 comparisons. Their choices enter one Elo rating with equal weight, computed in the same way as for the humans.

\begin{table}[t]
  \caption{Spearman correlation of the human and VLM judgments with the scores. \bench{} evaluations are highly correlated with both VLM and human perception.}
  \vspace{-.3cm}
  \label{tab:judge_corr}
  \centering\footnotesize
  \begin{tabular}{@{}lcccc@{}}
    \toprule
    & \textbf{Obj.} & \textbf{Lay.} & \textbf{Vis.} & \textbf{Overall} \\
    \midrule
    Human & 0.99 & 0.97 & 0.97 & 0.96 \\
    VLM judge & 1.00 & 0.98 & 0.97 & 0.97 \\
    \bottomrule
  \end{tabular}
  \vspace{-0.3cm}
\end{table}

\begin{table}[t]
  \caption{Agreement (\%) between the judges' choices and each metric. For the human judgments of objects, layout, and appearance, the same aspect metric has the highest (or tied-highest) agreement.}
  \vspace{-.3cm}
  \label{tab:supp_perception_agreement}
  \centering\footnotesize
  \setlength{\tabcolsep}{3pt}
  \resizebox{\linewidth}{!}{\begin{tabular}{@{}l cccc cccc@{}}
    \toprule
    & \multicolumn{4}{c}{\textbf{Human}} & \multicolumn{4}{c}{\textbf{VLM}} \\
    \cmidrule(lr){2-5}\cmidrule(l){6-9}
    \textbf{Metric} & Objects & Layout & Appear. & Overall & Objects & Layout & Appear. & Overall \\
    \midrule
    Geometry & 74.5 & 76.4 & 73.3 & 75.0 & 83.1 & 84.6 & 83.9 & 84.1 \\
    Object matching & \textbf{84.9} & 85.6 & 83.3 & 84.8 & \textbf{92.6} & 91.6 & 92.6 & 92.6 \\
    Layout & 84.1 & \textbf{86.3} & 83.3 & \textbf{85.1} & 92.0 & \textbf{93.2} & \textbf{93.0} & \textbf{93.2} \\
    Visual fidelity & \textbf{84.9} & 84.6 & \textbf{84.9} & 84.8 & 91.7 & 90.1 & 91.4 & 91.4 \\
    Physical stability & 60.2 & 62.5 & 59.8 & 61.1 & 63.9 & 66.1 & 64.4 & 64.6 \\
    Overall & 82.7 & 85.3 & 82.2 & 83.4 & 90.4 & 91.6 & 91.4 & 91.4 \\
    \bottomrule
  \end{tabular}}
  \vspace{-0.15cm}  %
\end{table}

\para{Agreement with the metrics.} At the level of the base models, each perceptual metric ranks the 15 configurations almost identically to the human and VLM Elo ratings of the corresponding question, and the overall score to those of the overall question, with Spearman correlations of at least 0.95 (\cref{tab:judge_corr}). \cref{tab:supp_perception_agreement} compares the individual choices with the metrics: for each question and metric, it reports how often the reconstruction chosen by the judge also scores higher in the metric on that scene. The perceptual metrics agree with 83--86\% of the human choices and 90--93\% of the VLM choices. For the objects, layout, and appearance questions, human agreement is highest (or equally high) for the corresponding metric, indicating that our metrics match human perception in the aspects they are defined for. The VLM judges, in contrast, agree most with the layout metric for the appearance question, indicating that their judgment of appearance differs from that of humans and from our metrics. Geometry and physical stability agree clearly less with overall judgments by both humans and VLMs. Therefore, they hardly reflect the objective aspects, whereas our overall score weights them equally with the perceptual aspects.

\section{Methods}
\label{sec:supp_methods}
\subsection{Cost}
\label{sec:supp_cost}
We report the cost of every run at the OpenRouter list prices of each model (\cref{tab:supp_prices}), computed from the input, cached-input, and output tokens that the Codex CLI reports per run. The cost covers the tokens of the base model only; the GPU time of the tools (\eg, BLASt3R, SAM~3, MoGe-3 and Hunyuan3D~2.1) is not included, but the time the agent waits for them is part of the wall-clock time. The tokens we report are the sum of input tokens (including cached and image tokens) and output tokens (including reasoning tokens). The time is the summed wall-clock time of the agent's calls, where agents that work in parallel count once. For \comp{best-of-$N$}, the cost and the time are summed over all $N$ runs and the selection.

\providecommand{\mlogo}[1]{\raisebox{-0.18em}{\includegraphics[height=0.95em]{fig/logos/#1}}\hspace{0.3em}}
\begin{table}[t]
  \caption{Prices (USD per million tokens) used for the cost. Retrieved on 2026-11-07, for GPT-6.2 Astra, GPT-6.2 Sol and Claude Fable 5.2 on 2026-11-21. OpenRouter lists no cached-input price for Gemma 4 31B, so its cached input is charged at the input price.}
  \vspace{-.3cm}
  \label{tab:supp_prices}
  \centering\footnotesize
  \setlength{\tabcolsep}{4pt}
  \begin{tabular}{@{}l ccc@{}}
    \toprule
    \textbf{Model} & \textbf{Input} & \textbf{Cached input} & \textbf{Output} \\
    \midrule
    \mlogo{openai}GPT-6 Astra & 10.00 & 1.00 & 50.00 \\
    \mlogo{openai}GPT-6.2 Astra & 8.00 & 0.40 & 40.00 \\
    \mlogo{openai}GPT-6.2 Sol & 2.00 & 0.10 & 10.00 \\
    \mlogo{claude}Claude Opus 5.5 & 4.00 & 0.20 & 20.00 \\
    \mlogo{claude}Claude Fable 5.2 & 8.00 & 0.20 & 40.00 \\
    \mlogo{gemini}Gemini 4 Argon & 2.00 & 0.10 & 10.00 \\
    \mlogo{zai}GLM 5.3 Flash & 0.15 & 0.03 & 0.50 \\
    \mlogo{kimi}Kimi K3.1 Pro & 2.00 & 0.20 & 10.00 \\
    \mlogo{deepseek}DeepSeek V4.1 Flash 1017 & 0.006 & 0.005 & 0.50 \\
    \mlogo{qwen}Qwen3.8 Flash & 0.15 & 0.016 & 0.47 \\
    \mlogo{qwen}Qwen3.8 27B & 0.15 & 0.0375 & 1.875 \\
    \mlogo{gemma}Gemma 4 31B & 0.20 & 0.20 & 0.40 \\
    \bottomrule
  \end{tabular}
  \vspace{-0.5cm}
\end{table}

\begin{table*}[t]
  \caption{Harness components in detail.}
  \vspace{-.3cm}
  \label{tab:supp_components}
  \centering\footnotesize
  \setlength{\tabcolsep}{4pt}
  \begin{tabular}{@{}l p{0.25\linewidth} p{0.6\linewidth}@{}}
    \toprule
    \textbf{Category} & \textbf{Component} & \textbf{What changes for the agent} \\
    \midrule
    Compute       & Keep improving~\cite{yin2026vision,hu2024scenecraft} & after it delivers, the agent is asked to continue improving the scene in the same session, for up to ten rounds; every round is scored \\
                  & Best-of-$N$~\cite{gu2025blendergym,yin2026vision} & $N$ independent runs of the default harness; the scene whose renders best match the input photos in DINOv3 similarity is kept \\
    \midrule
    Organization  & Planner + worker~\cite{sun20253d,lu2025ll3m} & a planner agent writes the reconstruction plan, a worker agent carries it out \\
                  & Worker + critic~\cite{pfaff2026scenesmith,lu2025ll3m,xia2026sage} & a critic agent compares the worker's renders with the photos and lists the issues the worker fixes \\
                  & Per-object builders + assembler~\cite{liu2025worldcraft} & the assembler lists the objects; one builder agent models each object; the assembler places them \\
                  & Per-region refiners~\cite{li2026recursive} & one agent builds the whole scene, then one agent per region refines it \\
                  & Geometry, material, lighting workers~\cite{he2026seig,wang2026ezblender,liu2026simworlds} & three agents in sequence, one per stage \\
                  & Orchestrator~\cite{liu2025worldcraft,pfaff2026scenesmith} & an orchestrator agent splits the task and delegates it to worker and critic agents \\
    \midrule
    Instructions  & Modeling instructions~\cite{lu2025ll3m,sun20253d} & object-modeling guidelines of open-source Blender agent skills in the prompt \\
                  & Plan, then work~\cite{yin2026vision,lu2025ll3m} & single-agent counterpart of planner + worker \\
                  & Work, then self-review~\cite{yin2026vision} & single-agent counterpart of worker + critic \\
                  & One object at a time~\cite{liu2025worldcraft,sun2025layoutvlm} & single-agent counterpart of per-object builders + assembler \\
                  & Region by region~\cite{li2026recursive} & single-agent counterpart of per-region refiners \\
                  & Geometry, materials, lighting~\cite{liu2026simworlds,he2026seig} & single-agent counterpart of the three stage workers \\
    \midrule
    Tools         & Reference geometry~\cite{li2026legoanything} & a metric point cloud and per-photo depth of the scene from BLASt3R~\cite{leroy2026blast3r}, loaded hidden into the Blender scene \\
                  & Segmentation~\cite{li2026legoanything,ma2026rest3d} & CropFormer~\cite{qi2022cropformer} segments every entity of a photo; SAM~3~\cite{carion2026sam3} segments objects by text or point prompts, to find, count and locate the objects \\
                  & Render check~\cite{li2026legoanything} & renders the scene at a photo's camera and compares its segmentation, depth and normals with SAM~3 masks and MoGe-3~\cite{kong2026moge3} depth and normals of the photo \\
                  & Retrieval~\cite{yang2024holodeck,hu2024scenecraft,yang2026sceneweaver} & text search over the Objaverse~\cite{deitke2023objaverse} assets curated by Holodeck~\cite{yang2024holodeck}, and import of the chosen asset \\
                  & Generation~\cite{pfaff2026scenesmith,yin2026vision,xia2026sage} & Qwen-Image 2.1~\cite{wu2025qwenimage} completes and isolates an object from the photos; Hunyuan3D 2.1~\cite{hunyuan3d2025hunyuan3d21} turns the image into a mesh \\
                  & Layout solver~\cite{yang2024holodeck,sun2025layoutvlm,hu2024scenecraft,liu2025worldcraft} & the agent writes spatial constraints between objects; the SceneCraft~\cite{hu2024scenecraft} solver optimizes the placement \\
                  & Geometry check~\cite{xia2026sage,pfaff2026scenesmith,yang2026sceneweaver} & a script reports interpenetrating and unsupported objects of the current scene \\
    \bottomrule
  \end{tabular}
  \vspace{-0.5cm}
\end{table*}

\subsection{Implementation Details}
\label{sec:supp_impl}
All reported runs use the Codex CLI 0.154.0 and Blender 5.2.2. The agent controls a running Blender instance through the Blender MCP server~\cite{ahujasid2025blendermcp} (version 1.8.3), reduced to five tools: scene information, object information, viewport screenshot, add-on status, and the execution of Blender Python code; its asset integrations are removed. The workspace of a run holds the input photos, a \texttt{cameras.json} with the pose and intrinsics of each photo, and a \texttt{start.blend} that opens with one camera per photo at its pose and the photo as its background. Models other than GPT-6 Astra are served through an OpenAI-compatible Responses API, with a context window of 272k tokens and automatic compaction at 245k tokens. The task prompt is shown in \cref{fig:supp_task_prompt}. A component appends ``Follow the instructions below during your work.'' and its own instructions to the end of the task prompt, and loads skills and MCP servers (if applicable). A run ends when the agent ends its turn, and the saved \texttt{scene.blend} is the delivered scene. There is no time or token limit. Each agent runs in a sandbox that exposes only its own run directory and the tools. The logs of every reported run are further checked by a script, and we find no access outside the sandbox.

\begin{figure}[t]
  \centering
  \fbox{\parbox{0.95\linewidth}{\scriptsize\fontencoding{T1}\fontfamily{DejaVuSans-TLF}\selectfont
  Reconstruct the room in the photos as a 3D scene in Blender, using the Blender MCP tools.\\[3pt]
  The open Blender scene has one camera per photo, at its real pose, with the photo as its background image. The photos are in \texttt{images/}; poses and intrinsics are in \texttt{cameras.json} (metres, z up).\\[3pt]
  Model the walls, floor, ceiling, doors, windows and every visible object, at real scale, so the scene matches the photos in shape and appearance from these cameras and from new viewpoints. Give each object a descriptive name and a matching material. When an object is made of several parts, parent all its parts to one empty named after the object. Do not change the cameras. Work only in the current directory.\\[3pt]
  Use the Cycles render engine, and set up the lights, world and render settings for it in scene.blend.\\[3pt]
  Save the scene as \texttt{scene.blend} in the current directory. When you stop, the saved \texttt{scene.blend} is your final result.}}
  \vspace{-.3cm}
  \caption{The task prompt of the default harness.}
  \label{fig:supp_task_prompt}
  \vspace{-0.5cm}
\end{figure}

\subsection{Harness Components}
\label{sec:supp_components}
\cref{tab:supp_components} describes every component in more detail. The prompts and skills of each component are written to work with the default harness, while referencing the design of the cited systems.

\begin{figure*}[t]
  \centering
  \includegraphics[width=\linewidth]{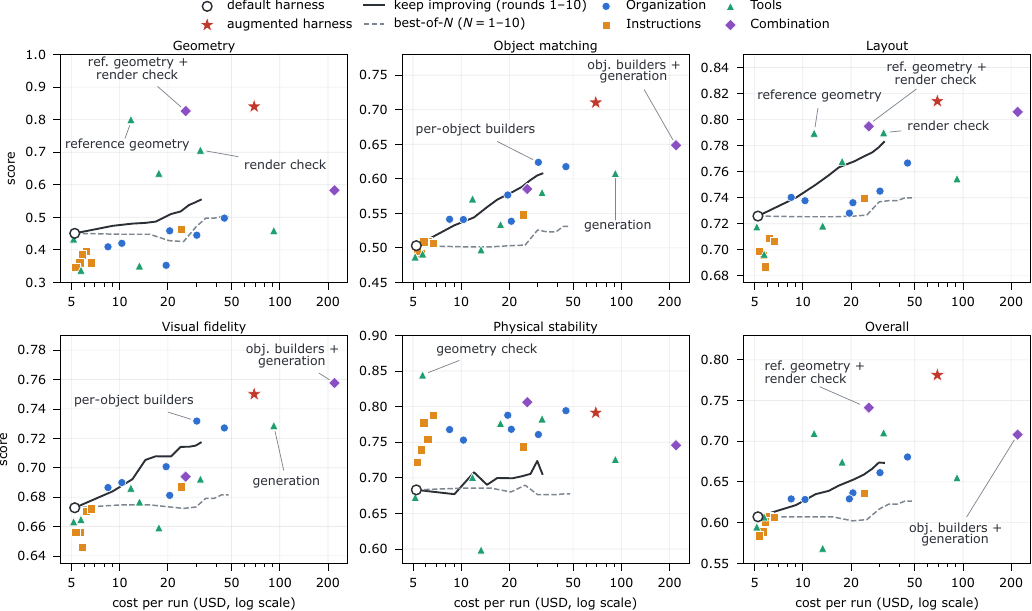}
  \vspace{-.7cm}
  \caption{Score against cost per run on the eight main scenes (GPT-6 Astra, high thinking). The keep-improving curve (rounds 1--10) is the baseline for spending more compute; the dashed curve is best-of-$N$ for $N=1,\dots,10$, whose pool always contains the run of the default harness. Each marker is one component or combination (open circle: default harness, star: augmented harness); the components selected in \dcref{sec:exp_components}{Sec.~4.3} and their combinations are labeled in the aspects they target.}
  \label{fig:supp_score_cost}
  \vspace{-0.5cm}
\end{figure*}

\subsection{\texorpdfstring{Non-Agentic}{Non-Agentic} References}
\label{sec:supp_classic}
The non-agentic references reconstruct the scene from the same posed photos. BLASt3R~\cite{leroy2026blast3r} predicts a dense point cloud with the given intrinsics and camera poses held fixed. HY-World 2.0~\cite{hy2026hyworld20} without its panorama stage then generates videos along trajectories retargeted to the input cameras, with its memory initialized from the input photos and the BLASt3R points, and trains 3D Gaussians on the generated frames and the input photos with its own trainer for 8,000 steps; this takes about 1.4\,h per scene on one A100 GPU. In the density study, HY-World 2.0 uses its panorama stage for the single-view input, with the panorama generated by Gimbal360~\cite{lu2026gimbal360}, and for the denser inputs it generates at most as many trajectories as the sparse input has views. 3DGS~\cite{kerbl20233dgs} is trained with gsplat and MCMC densification for 30,000 steps on the input photos, initialized from the BLASt3R points, with a depth loss to the BLASt3R depth and at most 3M Gaussians. $\pi^3$X~\cite{wang2026pi3} predicts a point cloud conditioned on the given intrinsics and poses. Since its prediction does not follow the input poses exactly, we align it back to the ground-truth poses before evaluation. We score each reference exactly as the agents on the aspects that are defined for it: the point clouds on geometry only, and the Gaussians on geometry, layout, and visual fidelity. Gaussians have neither object instances nor rigid bodies, so object matching, physical stability, and thus the overall score are not defined for them.

\providecommand{\mlogo}[1]{\raisebox{-0.18em}{\includegraphics[height=0.95em]{fig/logos/#1}}\hspace{0.3em}}
\begin{table*}[t]
  \caption{Newly released base models in the default harness on the 20 real scenes, scored and priced as in \dcref{tab:base_models}{Tab.~3} (list prices in \cref{tab:supp_prices}). The best models of \dcref{tab:base_models}{Tab.~3} are listed for reference (bottom). Metric are shaded from {\setlength{\fboxsep}{1pt}\colorbox{BrickRed!31}{worst}} to {\setlength{\fboxsep}{1pt}\colorbox{ForestGreen!31}{best}} within each column.}
  \vspace{-.3cm}
  \label{tab:supp_new_models}
  \centering\footnotesize
  \setlength{\tabcolsep}{4pt}
  \begin{tabular}{@{}ll cccccc rrr@{}}
    \toprule
    & & \multicolumn{6}{c}{\textbf{Metrics}} & \multicolumn{3}{c}{\textbf{Cost}} \\
    \cmidrule(lr){3-8} \cmidrule(l){9-11}
    \textbf{Model} & \textbf{Thinking} & \textbf{Geo.}$\uparrow$ & \textbf{Obj.}$\uparrow$ & \textbf{Lay.}$\uparrow$ & \textbf{Vis.}$\uparrow$ & \textbf{Phys.}$\uparrow$ & \textbf{Overall}$\uparrow$ & \textbf{\$}$\downarrow$ & \textbf{Tok.\,(M)}$\downarrow$ & \textbf{Min.}$\downarrow$\\
    \midrule
    \mlogo{openai}GPT-6.2 Astra & low & \cellcolor{BrickRed!31}0.256 & \cellcolor{BrickRed!31}0.293 & \cellcolor{BrickRed!31}0.662 & \cellcolor{BrickRed!31}0.574 & \cellcolor{BrickRed!31}0.701 & \cellcolor{BrickRed!31}0.497 & 1.86 & 1.0 & 8 \\
    \mlogo{openai}GPT-6.2 Astra & high & \cellcolor{ForestGreen!15}0.642 & \cellcolor{ForestGreen!18}0.651 & \cellcolor{ForestGreen!19}0.821 & \cellcolor{ForestGreen!21}0.775 & \cellcolor{BrickRed!17}0.728 & \cellcolor{ForestGreen!17}0.724 & 6.09 & 5.6 & 19 \\
    \mlogo{openai}GPT-6.2 Astra & max & \cellcolor{ForestGreen!31}\textbf{0.773} & \cellcolor{ForestGreen!31}\textbf{0.750} & \cellcolor{ForestGreen!31}\textbf{0.860} & \cellcolor{ForestGreen!31}\textbf{0.816} & 0.759 & \cellcolor{ForestGreen!31}\textbf{0.791} & 14.61 & 13.7 & 34 \\
    \mlogo{openai}GPT-6.2 Sol & low & \cellcolor{BrickRed!22}0.334 & \cellcolor{BrickRed!9}0.452 & \cellcolor{BrickRed!14}0.715 & 0.688 & \cellcolor{BrickRed!21}0.721 & \cellcolor{BrickRed!13}0.582 & 0.69 & 1.9 & 14 \\
    \mlogo{openai}GPT-6.2 Sol & high & \cellcolor{ForestGreen!8}0.581 & \cellcolor{ForestGreen!11}0.604 & \cellcolor{ForestGreen!13}0.801 & \cellcolor{ForestGreen!16}0.757 & \cellcolor{BrickRed!9}0.743 & \cellcolor{ForestGreen!11}0.697 & 1.66 & 5.7 & 30 \\
    \mlogo{openai}GPT-6.2 Sol & max & \cellcolor{ForestGreen!20}0.679 & \cellcolor{ForestGreen!23}0.688 & \cellcolor{ForestGreen!21}0.829 & \cellcolor{ForestGreen!24}0.788 & \cellcolor{BrickRed!5}0.752 & \cellcolor{ForestGreen!22}0.747 & 2.93 & 11.4 & 54 \\
    \mlogo{claude}Claude Fable 5.2 & low & \cellcolor{BrickRed!12}0.414 & \cellcolor{BrickRed!16}0.404 & \cellcolor{BrickRed!18}0.703 & \cellcolor{BrickRed!27}0.588 & \cellcolor{ForestGreen!14}0.788 & \cellcolor{BrickRed!14}0.579 & 4.56 & 2.8 & 12 \\
    \mlogo{claude}Claude Fable 5.2 & high & \cellcolor{ForestGreen!23}0.705 & \cellcolor{ForestGreen!17}0.648 & \cellcolor{ForestGreen!15}0.809 & \cellcolor{ForestGreen!8}0.724 & \cellcolor{ForestGreen!10}0.781 & \cellcolor{ForestGreen!19}0.733 & 32.77 & 22.4 & 69 \\
    \mlogo{claude}Claude Fable 5.2 & xhigh & \cellcolor{ForestGreen!23}0.708 & \cellcolor{ForestGreen!23}0.689 & \cellcolor{ForestGreen!20}0.823 & \cellcolor{ForestGreen!10}0.734 & \cellcolor{ForestGreen!31}\textbf{0.821} & \cellcolor{ForestGreen!23}0.755 & 75.71 & 56.3 & 152 \\
    \midrule
    \mlogo{openai}GPT-6 Astra & max & 0.532 & \cellcolor{ForestGreen!7}0.572 & \cellcolor{ForestGreen!3}0.770 & \cellcolor{ForestGreen!10}0.733 & \cellcolor{BrickRed!28}0.708 & \cellcolor{ForestGreen!4}0.663 & 8.94 & 4.9 & 35 \\
    \mlogo{claude}Claude Opus 5.5 & xhigh & \cellcolor{ForestGreen!16}0.646 & \cellcolor{ForestGreen!5}0.556 & \cellcolor{ForestGreen!10}0.792 & 0.689 & \cellcolor{ForestGreen!26}0.812 & \cellcolor{ForestGreen!12}0.699 & 46.88 & 73.0 & 143 \\
    \bottomrule
  \end{tabular}
  \vspace{-0.5cm}
\end{table*}

\section{Results}
\label{sec:supp_results}
\subsection{Components against Keep Improving}
\label{sec:supp_keep}
As described in \dcref{sec:exp_components}{Sec.~4.3}, a component is only effective if it improves more than spending the same cost on the default harness would. We take \comp{keep improving} as this baseline: after each of its ten rounds, we score the scene and record the cumulative cost, which gives a score--cost curve per aspect. \cref{fig:supp_score_cost} plots the curve of \comp{keep improving} and the performance of harness componnets of each aspect. A component is effective if it lies above the curve in the aspects it targets.

Against this baseline, a few components are effective in their targeted aspects. \comp{Reference geometry} and the \comp{render check} lie above the curve in geometry and layout, the \comp{per-object builders} in object matching and visual fidelity, and the \comp{geometry check} in physical stability. \comp{Generation} costs more than ten rounds of \comp{keep improving} and reaches about the same object matching and visual fidelity. The other organization and instruction components lie on or below the curve in the aspects they target; they lie above it only in physical stability, the one aspect that \comp{keep improving} hardly improves. On the overall score, the combinations lie well above the curve and the augmented harness reaches the highest score of all harnesses.

\subsection{Run-to-Run Variance}
\label{sec:supp_variance}
An agent run is stochastic: the same harness on the same scene gives a different scene every time. We measure this variation with the ten independent runs of the default harness that \comp{best-of-$N$} draws from, on each of the eight scenes (\cref{tab:supp_variance}). For a single run, the standard deviation is largest for geometry and physical stability at around $0.1$ in our metrics. Object matching, layout, visual fidelity, and the overall score vary less.

The benchmark results are means across 8 scenes (harness study) or 20 scenes (base models), where variation from individual runs partly cancels out. We measure the standard deviation of the eight-scene mean directly over the ten runs, and scale it by $\sqrt{\nicefrac{8}{20}}$ for the 20 scenes, assuming independent runs and a similar variation in the other scenes. Both are small compared with the differences that the main findings rest on, such as the gains of the measurement components in geometry, of the geometry check in physical stability and of the augmented harness in the overall score (\dcref{tab:components}{Tab.~4}), so these findings are not an artifact of the run-to-run variation.

\begin{table}[t]
  \caption{Standard deviations of one run and the averaged metrics. Computed over ten independent runs of the default harness (GPT-6 Astra, high thinking) on 8 real scenes. The standard deviation of the 20-scene mean is estimated by scaling the standard deviation of the 8-scene mean by $\sqrt{\nicefrac{8}{20}}$.}
  \vspace{-.3cm}
  \label{tab:supp_variance}
  \centering\footnotesize
  \setlength{\tabcolsep}{3pt}
  \resizebox{\linewidth}{!}{\begin{tabular}{@{}l cccccc@{}}
    \toprule
    & \textbf{Geo.} & \textbf{Obj.} & \textbf{Lay.} & \textbf{Vis.} & \textbf{Phys.} & \textbf{Overall} \\
    \midrule
    Single run           & 0.109 & 0.037 & 0.026 & 0.025 & 0.092 & 0.037 \\
    8-scene mean         & 0.038 & 0.015 & 0.011 & 0.009 & 0.027 & 0.015 \\
    20-scene mean (exp.) & 0.024 & 0.009 & 0.007 & 0.006 & 0.017 & 0.009 \\
    \bottomrule
  \end{tabular}}
  \vspace{-0.5cm}
\end{table}

\subsection{More Visual Results}
\label{sec:supp_visual}
\begin{figure*}[p]
  \centering
  \includegraphics[width=\linewidth]{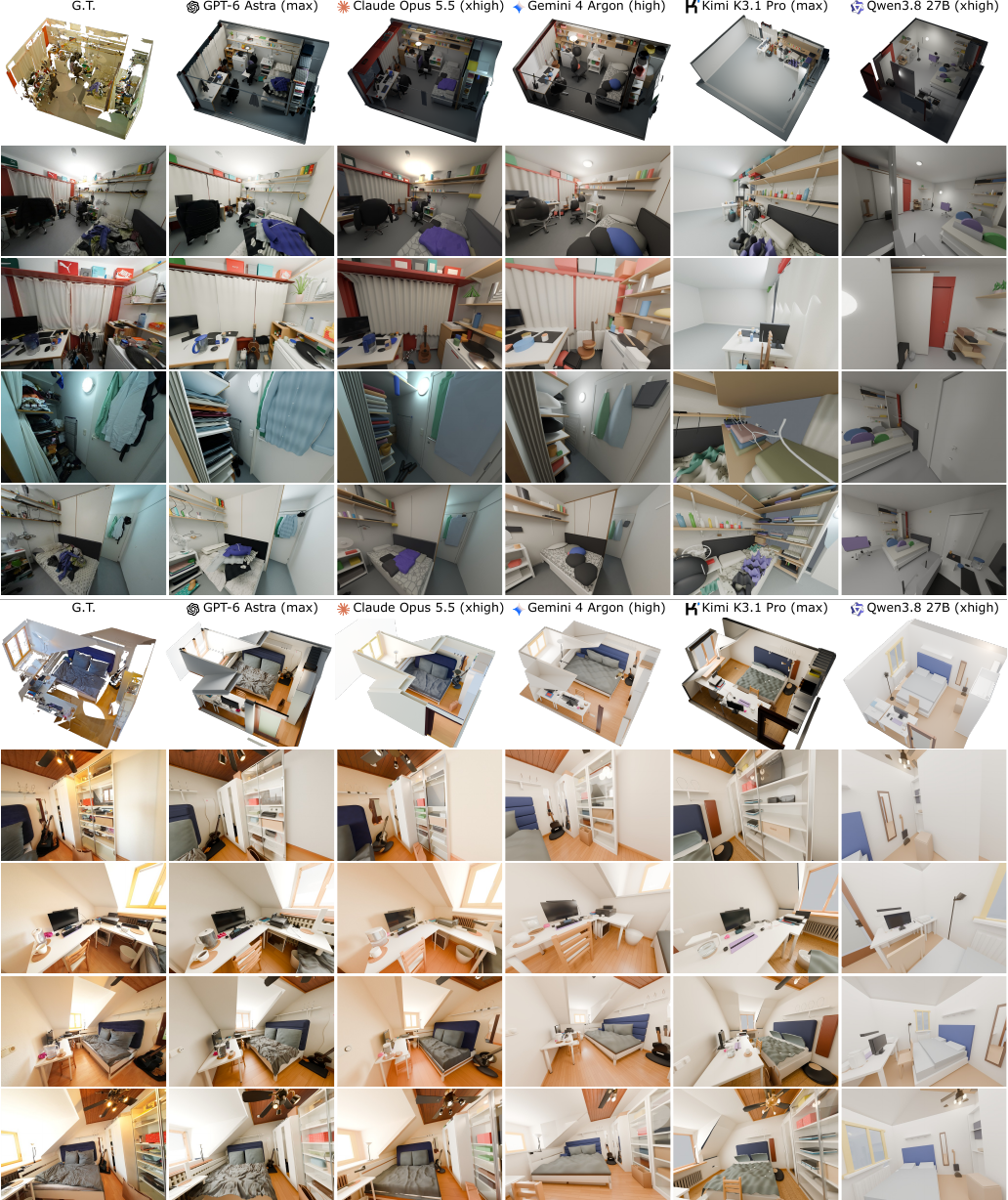}
  \vspace{-.7cm}
  \caption{Reconstructions by the base models in the default harness at held-out views. The open-weight models fall behind the closed models in room structure, object recognition, and object placement.}
  \label{fig:supp_visual_base}
  \vspace{-0.5cm}
\end{figure*}

\begin{figure*}[p]
  \centering
  \includegraphics[width=\linewidth]{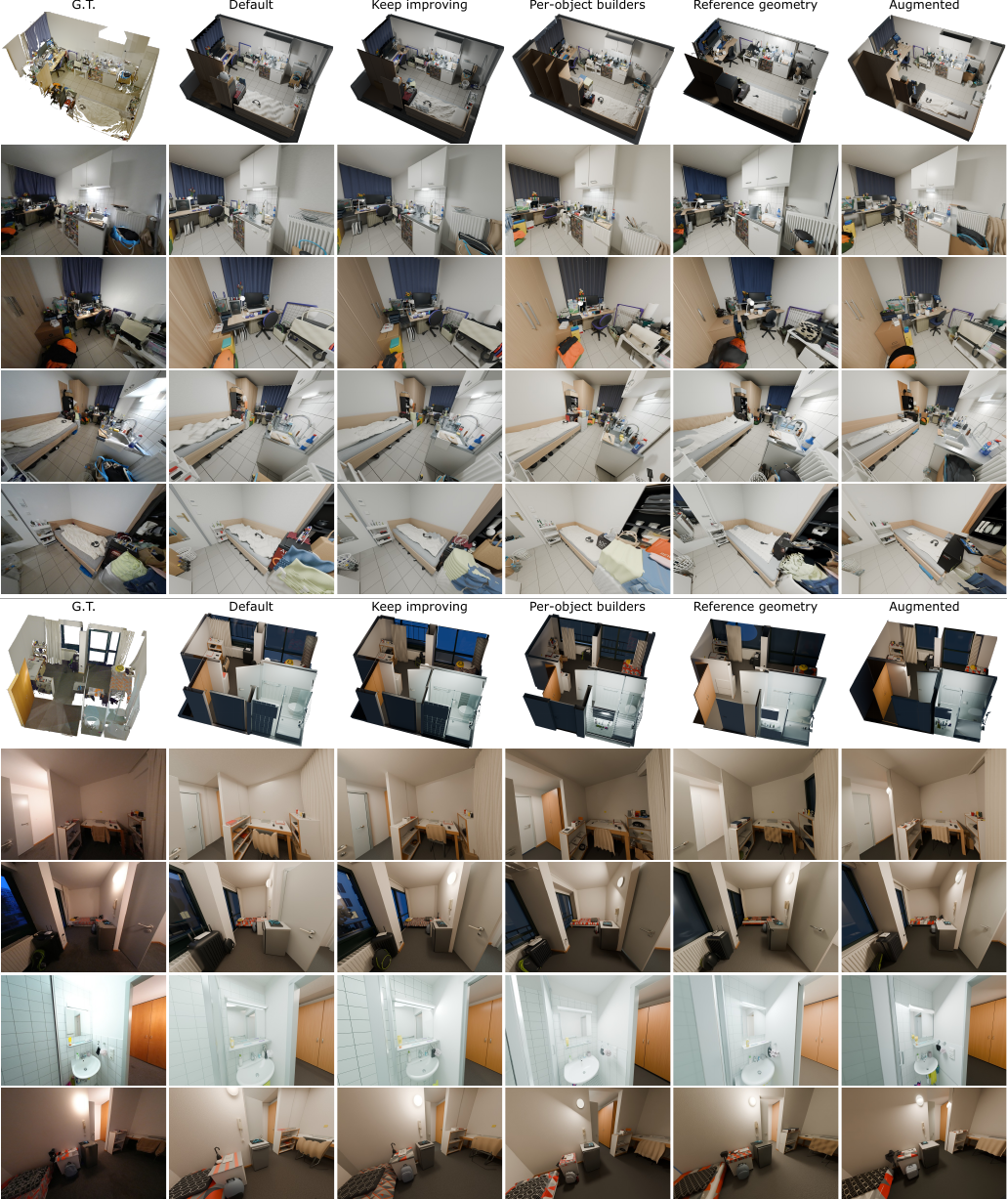}
  \vspace{-.7cm}
  \caption{Reconstructions with different harnesses (GPT-6 Astra, high thinking) at held-out views. The harness study shows the effect of each harness component and yields an augmented harness that improves the overall score over the default harness.}
  \label{fig:supp_visual_harness}
  \vspace{-0.5cm}
\end{figure*}

In \cref{fig:supp_visual_base} we further show visual results of representative base models, including three top-tier closed models (GPT-6 Astra, Claude Opus 5.5, Gemini 4 Argon), one open large model (Kimi K3.1 Pro), and one open small model (Qwen3.8 27B). We further present visual comparisons of the harnesses in \cref{fig:supp_visual_harness}, which include the default harness and the \comp{keep improving} as references, the \comp{per-object builders} and the \comp{reference geometry} as effective components, and the augmented harness.

\subsection{Newly Released Models}
\label{sec:supp_new_models}
As an arena, \bench{} evaluates new base models as they are released. We evaluate three models released after our main experiments, GPT-6.2 Astra, GPT-6.2 Sol, and Claude Fable 5.2, in the default harness on the same 20 scenes (\cref{tab:supp_new_models}). GPT-6.2 Astra and Claude Fable 5.2 improve over GPT-6 Astra and Claude Opus 5.5 at every thinking level, and at their highest thinking level all three new models score higher overall than every model in \dcref{tab:base_models}{Tab.~3}. GPT-6.2 Astra at max thinking is the best in every aspect except physical stability, where the Claude models remain the strongest. GPT-6.2 Sol becomes the new choice for cost-effectiveness, as its overall score is close to that of Claude Fable 5.2 at less than \nicefrac{1}{20} of the price.

\end{document}